\pdfoutput=1
\documentclass{article}

\PassOptionsToPackage{hyphens}{url}
\usepackage{microtype}
\usepackage{graphicx}
\usepackage{booktabs}
\usepackage{multirow}
\usepackage{multicol}
\usepackage{tabularx}
\usepackage{array}
\usepackage{colortbl}
\usepackage{xcolor}
\usepackage{amsmath}
\usepackage{amssymb}
\usepackage{mathtools}
\usepackage{amsthm}
\usepackage{enumitem}
\usepackage{placeins}
\usepackage{hyperref}
\usepackage{xurl}

\usepackage[preprint]{icml2027}
\usepackage[capitalize,noabbrev]{cleveref}

\definecolor{linkink}{HTML}{244E70}
\hypersetup{
  pdftitle={UniFlow-IAD: A Unified Multimodal Model for Industrial Anomaly Detection, Grounding, and Generation},
  pdfauthor={Haoyu Zheng, Jiaqi Zhu, Wenqiao Zhang, Juncheng Li, Jun Xiao, Yueting Zhuang},
  pdfsubject={Preprint},
  linkcolor=linkink, citecolor=linkink, urlcolor=linkink
}
\renewcommand{\headrulewidth}{0.4pt}

\definecolor{gainc}{HTML}{2F6E4E}
\definecolor{costc}{HTML}{B44B5F}
\definecolor{mutedgray}{HTML}{F7F8FA}
\definecolor{calloutbg}{HTML}{FEFBF1}
\definecolor{calloutborder}{HTML}{D8C082}

\newcommand{\uniflow}{\textsc{UniFlow-IAD}}
\newcommand{\und}{\textsc{Und}}
\newcommand{\motgen}{\textsc{Gen}}
\newcommand{\imgtok}{\texttt{<img>}}
\newcommand{\gain}[1]{\textcolor{gainc}{#1}}
\newcommand{\cost}[1]{\textcolor{costc}{#1}}

\begin{document}
\raggedbottom
\thispagestyle{plain}
\twocolumn[
\begin{minipage}{\textwidth}
\centering
{\fontsize{18}{20.5}\selectfont\bfseries
\textcolor[HTML]{215E54}{UniFlow-IAD}: A Unified Multimodal Model for\\
Industrial Anomaly Detection, Grounding, and Generation\par}
\vspace{9pt}
{\large\bfseries Haoyu Zheng\textsuperscript{1}\quad
Jiaqi Zhu\textsuperscript{2}\quad
Wenqiao Zhang\textsuperscript{1*}\\[2pt]
Juncheng Li\textsuperscript{1}\quad
Jun Xiao\textsuperscript{1}\quad
Yueting Zhuang\textsuperscript{1}\par}
\vspace{4pt}
{\small \textsuperscript{1}Zhejiang University, China\qquad
\textsuperscript{2}National University of Singapore, Singapore\par}
\vspace{1pt}
{\footnotesize\textsuperscript{*}Corresponding author.\par}
\vspace{12pt}
\captionsetup{type=figure,skip=4pt}
{\includegraphics[width=\linewidth]{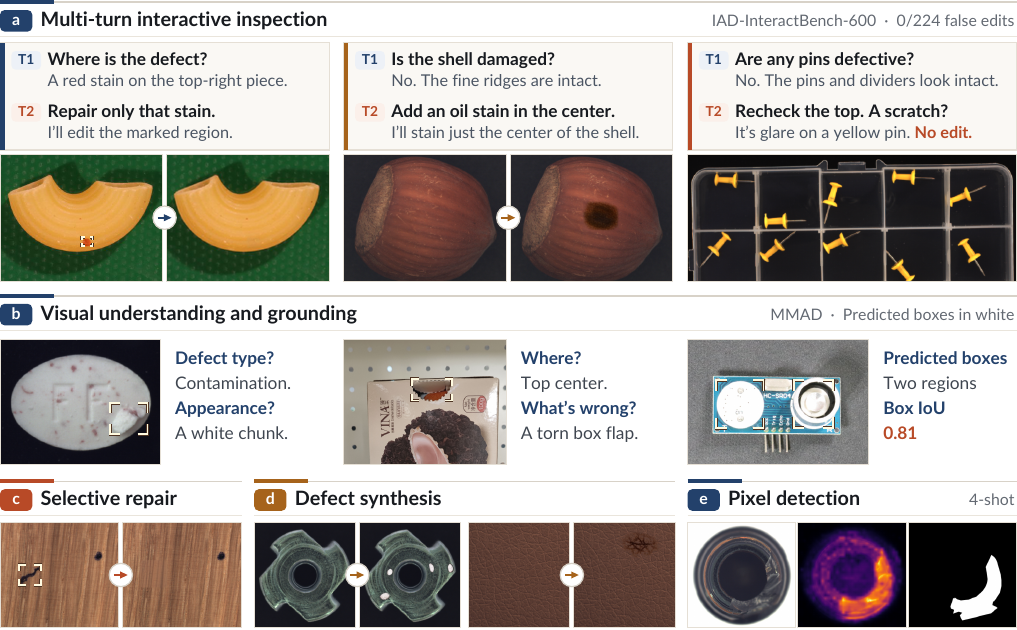}}\par
\caption{\textbf{One checkpoint for industrial inspection and editing.}
Each two-turn exchange ends in repair, synthesis, or no edit. We show crops and paraphrase the dialogue. MMAD answers and boxes come from separate runs. The bottom right shows a broken bottle rim from MVTec-AD, the \uniflow{} + DINOv2-L heatmap (brighter pixels indicate higher anomaly scores), and the ground-truth mask.}
\label{fig:teaser}
\end{minipage}
\icmlkeywords{Industrial Anomaly Detection, Unified Multimodal Models, Visual Grounding, Rectified Flow, Post-Training}
\vskip 0.08in
]

\makeatletter\global\icml@noticeprintedtrue\makeatother

\begingroup
\setlength{\leftmargini}{0pt}
\begin{abstract}
\fontsize{9.5}{10.7}\selectfont
A scratch interrupts the grain of wood. Finding the scratch and repairing it both require knowing how the grain should continue; deciding whether and where to intervene requires semantic understanding of the part.
We connect both capabilities inside \mbox{\textbf{\uniflow{}}}, a single permanently merged pixel-flow model adapted on \texttt{SenseNova-U1.5-8B-MoT} strictly from public source categories with no target-domain training images or test-time weight switching.
For inspection, we ask the generator to repair and to preserve the same noisy image given identical normal references; the pixelwise distance between its one-step predictions yields a symmetric \emph{counterfactual generative flow} (CGF) map before any edit is made.
For editing, the understanding branch interprets the request, grounds defects, and gates localized multi-step flow trajectories without modifying unrelated regions.
Across four held-out industrial benchmarks, one model reaches $79.48\%$ four-suite macro I-AUROC without external encoders (with frozen \texttt{DINOv2-L}, gated fusion reaches $82.28\%$ I-AUROC and additive fusion achieves $36.20\%$ P-AP), leads target-free defect synthesis on MVTec U-13 and VisA All-12, tops \texttt{MMAD-BBox} ($32.96\%$ \texttt{ACC@0.5}) while preserving \texttt{MMAD-MCQ 4K} ($77.12\%$), ties $13$B interactive routing ($94.33\%$) with $0/224$ false edits, and achieves selective multi-defect repair ($+11.24$~pp vs.\ shifted masks, $97.25\%$ non-target retention).
Project page: \url{https://chihaya-anon-chan.github.io/UniFlow-IAD/}.
\end{abstract}
\endgroup

\section{Introduction}
\label{sec:intro}

\begin{figure*}[t]
\centering
\includegraphics[width=0.94\textwidth]{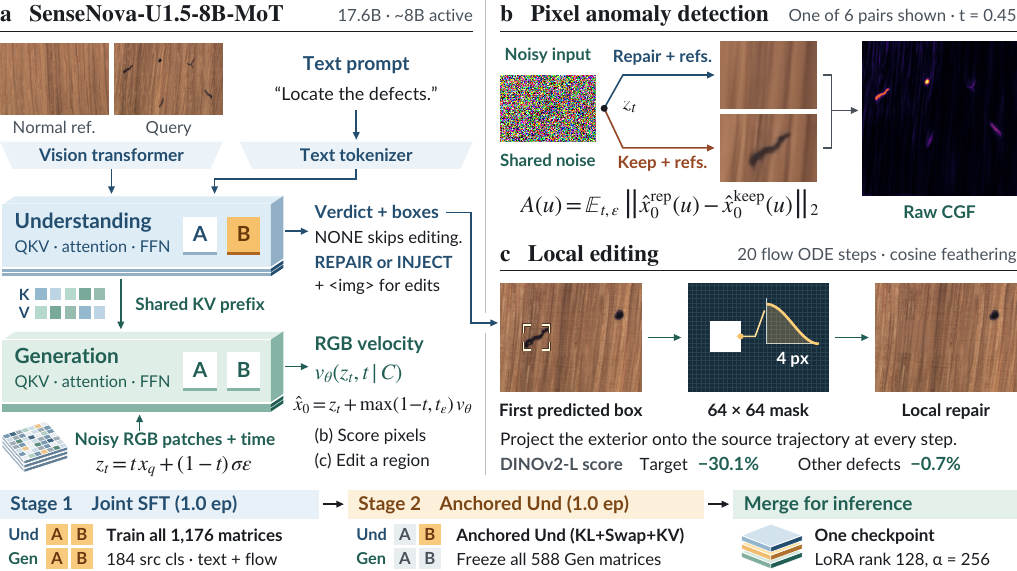}
\caption{\textbf{\uniflow{} architecture, symmetric CGF readout, local ODE editing, and two-stage training.}
\textbf{(a)}~Merged \texttt{SenseNova-U1.5-8B-MoT} couples \und{} and \motgen{} via shared KV prefixes; gold marks primary Stage-2 adaptation (\und{} LoRA-$B$; LoRA-$A$ uses $6{\times}$ lower lr, $588/588$ \motgen{} tensors frozen).
\textbf{(b)}~Symmetric matched-reference repair--preserve contrast yields anomaly map $A(u)$ ($1$ of $6$ draws).
\textbf{(c)}~Predicted box drives 20-step feathered ODE repair.}
\label{fig:arch}
\end{figure*}

Look at the dark streak on the wooden board in \cref{fig:arch}. Is it a scratch or part of the grain? Imagine restoring the board to normal: a scratch should disappear as the surrounding grain continues across it, whereas a natural dark stripe should remain. The change a repair would require is itself evidence for inspection.
Conversely, on an industrial assembly with a missing screw or two neighboring defects, pixel-level appearance alone cannot tell whether an empty hole is a logical fault or which defect an operator asked to repair.
\emph{Generation reveals where a product deviates from normality. Understanding determines whether, where, and how to intervene.}

Current industrial systems separate these capabilities across specialized models: frozen encoders for detection~\citep{roth2022patchcore,damm2025anomalydino,fuc2026anomalyvfm}, standalone generators for defect synthesis~\citep{sun2025anomalyany,jiang2026anomagic}, and vision--language models for grounding~\citep{adopd2025,adcopilot2025} or modular systems such as \texttt{IAD-Unify}~\citep{zheng2026iadunify}.
We bring both experts together inside one permanently merged Mixture-of-Transformers backbone (\texttt{SenseNova-U1.5-8B-MoT}, \citealp{sensenovau1}) and test cross-task synergy under strictly identical weights.

\paragraph{Generative evidence for inspection (\motgen{}$\to$Det) and semantic complementarity (\und{}$\to$Det).}
Prompt contrasts have guided image editing and synthesis~\citep{couairon2023diffedit,xu2025deltadeno}.
We use a symmetric matched-reference repair--preserve contrast on the same noisy image: both branches receive identical normal references, so the one-step velocity difference isolates pure repair intent as a pixel anomaly map (CGF).
Across $38$ held-out categories ($8{,}442$ images), combining pure CGF with understanding verdicts ($G{+}U$, zero external encoders) reaches $79.48\%$ macro I-AUROC---beating every single branch on all four suites and surpassing \texttt{AnomalyDINO} ($79.15\%$) and \texttt{MuSc} ($78.80\%$).
With frozen \texttt{DINOv2-L}, joint fusion climbs to $82.28\%$ I-AUROC ($+6.36$~pp on \texttt{MVTec-LOCO} logical anomalies) and additive CGF improves pixel AP in $29/38$ categories and PRO@30 in $36/38$, supported by $1{,}741$ bidirectional error-rescue events (\cref{fig:synergy}).

\paragraph{Understanding controls localized editing (\und{}$\to$Edit) with clean two-stage stability.}
We adapt \texttt{SenseNova-U1.5-8B-MoT} strictly on $184$ public source categories (\texttt{Real-IAD}, \citealp{wang2024realiad}; \texttt{Real-IAD\_Variety}, \citealp{realiad_variety}) in two integer-epoch stages: $1.0$ epoch of joint unified SFT followed by $1.0$ epoch of KL-, KV-, and swap-anchored understanding refinement with all $588$ generator LoRA tensors frozen.
Every headline understanding metric improves---including $+44.1$~pp grounding parse rate ($99.82\%$), $+4.8$~pp interactive routing ($94.33\%$, holding \texttt{REPAIR} at $170/188$ vs.\ $171$), and $+0.65$~pp \texttt{MMAD-MCQ 4K} ($77.12\%$, matching Base $77.02\%$)---while $130$ unclamped 20-step ODEs retain $38.68$~dB (repair) and $35.68$~dB (synthesis) fidelity (\cref{fig:drift}).
On $120$ multi-defect images, \und{} boxes drive $+11.24$~pp higher target suppression than shifted masks ($p{=}5.6\text{e-}9$) with $97.25\%$ non-target retention and $45.7$~dB exterior PSNR (vs.\ $38.9$~dB Base), while a zero-shot heatmap feedback probe documents the honest boundary of unadapted \motgen{}$\to$\und{} prompting (\cref{tab:app_rebuttal}B).

\paragraph{One model across four tasks.}
From the same unified model, \uniflow{} achieves top \texttt{MMAD-BBox} \texttt{ACC@0.5} ($32.96\%$) and \texttt{ACC@0.3} ($47.99\%$), leads target-free defect synthesis on MVTec U-13 ($25.36\%$ P-AP, $53.38\%$ PRO@30, $83.37\%$ I-AUROC; $44.9\times$ faster than \texttt{AnomalyAny}) and VisA All-12 ($14.38\%$ P-AP, $75.08\%$ I-AUROC), and leaves all $224$ no-edit interactions unchanged ($0/224$ false edits vs.\ $14$--$56$ for modular \texttt{FLUX.2} pipelines).

\section{Related Work}
\label{sec:related}

\paragraph{Unified Multimodal Models and Post-Training.}
HealthGPT combines medical image understanding and generation~\citep{lin2025healthgpt}. VideoRefer grounds queries in specific video objects~\citep{yuan2025videorefer}. MAKIMA uses masks to guide attention during video editing~\citep{zheng2026makima}. In inspection, the model must also decide whether a suspected defect warrants an edit.
In unified flow models~\citep{zhou2025transfusion,liang2024mixture,deng2025bagel,wu2025omnigen2,sensenovau1}, shared KV context can change a frozen generator's output as \und{} learns. While \citet{lin2026scientificgraphics} train graphics program synthesis with dual self-consistency, we measure consistency across stages by replaying matched edit trajectories.

\paragraph{Industrial inspection.}
Detectors use memory banks~\citep{roth2022patchcore}, prompts~\citep{jeong2023winclip,zhou2024anomalyclip}, transductive scoring~\citep{li2024musc}, or pretrained features~\citep{damm2025anomalydino,fuc2026anomalyvfm}.
Defect synthesis uses class-specific tuning~\citep{duan2023dfmgan,hu2024anomalydiffusion,song2025defectfill}, inpainting~\citep{jiang2026anomagic}, or test-time optimization~\citep{sun2025anomalyany}.
Industrial VLMs~\citep{gu2024anomalygpt,xu2025anomalyov,chao2025anomalyr1,adopd2025,adcopilot2025} address inspection QA~\citep{jiang2024mmad}. IAD-Unify links a shared language model to an editor~\citep{zheng2026iadunify}; \uniflow{} uses one model for inspection and editing.

\section{Method}
\label{sec:method}
\begin{table*}[t]
\centering
\caption{\textbf{Four-suite anomaly detection, pixel segmentation, and single-H200 latency across 38 categories ($8{,}442$ images).} All \uniflow{} rows evaluate one unified model (3-seed 4-shot splits, symmetric CGF; batch=1 timing with \texttt{cuda.synchronize()}, $N{=}20$; VRAM/ref-cache in \cref{sec:app_dedup}). Native $G{+}U$ beats \texttt{AnomalyDINO} and \texttt{MuSc}; fast \texttt{+DINOv2-L+\und{}} ($142.3$~ms) reaches $82.03\%$ I-AUROC; adding CGF lifts PRO@30 ($36/38$), P-AP ($29/38$), and GoodsAD ($6/6$; \cref{tab:app_p1}).}
\label{tab:detection}
\vspace{0.12em}
\scriptsize
\renewcommand{\arraystretch}{1.0}
\setlength{\tabcolsep}{3.4pt}
\begin{tabular}{@{}lllcccccc@{}}
\toprule
\textbf{Method} & \textbf{Backbone / Signals} & \textbf{Protocol} & \textbf{I-AUROC} & \textbf{P-AUROC} & \textbf{PRO@30} & \textbf{P-AP} & \textbf{P-F1max} & \textbf{ms/img} \\
\midrule
\texttt{PatchCore}~\citep{roth2022patchcore} & WRN-50-2 & 4-shot & 73.29 & 88.13 & 70.50 & 29.45 & 32.23 & --- \\
\texttt{WinCLIP}~\citep{jeong2023winclip} & CLIP ViT-L/14 & 0-shot & 67.28 & 57.38 & 30.79 & 4.95 & 9.66 & --- \\
\texttt{WinCLIP+}~\citep{jeong2023winclip} & CLIP ViT-L/14 & 4-shot & 70.22 & 87.83 & 71.79 & 23.61 & 29.91 & $48.5$ \\
\texttt{AnomalyCLIP}~\citep{zhou2024anomalyclip} & ViT-L/14@336 & 0-shot & 72.74 & 81.13 & 72.13 & 19.82 & 26.14 & --- \\
\texttt{MuSc}~\citep{li2024musc} & Transductive & 0-shot & 78.80 & 89.08 & 79.50 & 36.01 & --- & --- \\
\texttt{AnomalyVFM}~\citep{fuc2026anomalyvfm} & C-RADIOv4-H & 0-shot & 80.57 & 83.81 & 77.06 & 26.37 & 30.90 & --- \\
\texttt{AnomalyDINO}~\citep{damm2025anomalydino} & DINOv2-L & 4-shot & 79.15 & \textbf{91.70} & 77.84 & 36.13 & --- & --- \\
\midrule
\texttt{DINOv2-L} (\emph{frozen baseline}) & DINOv2-L (frozen) & 4-shot & 80.30 & 90.32 & 80.97 & 34.93 & 39.29 & $23.7$ \\
\rowcolor{mutedgray} \uniflow{} (Pure CGF $G_{\text{cal}}$) & MoT \motgen{} only (native) & 4-shot & 71.56 & 79.13 & 63.99 & 20.63 & 25.49 & $845.5$ \\
\rowcolor{mutedgray} \textbf{\uniflow{} (Native $G{+}U$)} & MoT \motgen{} + \und{} (native) & 4-shot & 79.48 & 79.13 & 63.99 & 20.63 & 25.49 & $967.3$ \\
\rowcolor{mutedgray} \textbf{\uniflow{} (+DINOv2-L + \und{}, fast)} & MoT \und{} + DINOv2-L (no CGF) & 4-shot & 82.03 & 90.32 & 80.97 & 34.93 & 39.29 & $142.3$ \\
\rowcolor{mutedgray} \textbf{\uniflow{} (+DINOv2-L + CGF)} & MoT \motgen{} + DINOv2-L & 4-shot & 81.18 & 90.39 & \textbf{81.50} & \textbf{36.20} & \textbf{39.97} & $869.3$ \\
\rowcolor{mutedgray} \textbf{\uniflow{} (+DINOv2-L + CGF + \und{})}\textsuperscript{$\dagger$} & MoT + DINOv2-L (gated+$U$) & 4-shot & \textbf{82.28} & 90.40 & 81.49 & 36.03 & 39.86 & $987.9$ \\
\multicolumn{3}{@{}l}{\emph{Best \uniflow{} gain over frozen \texttt{DINOv2-L} baseline ($\Delta$, pp)}} & \gain{$+1.98$} & $+0.08$ & \gain{$+0.53$} & \gain{$+1.27$} & \gain{$+0.68$} & $+964.2$ \\
\bottomrule
\end{tabular}
\par\vspace{0.15em}\noindent\parbox{\textwidth}{\scriptsize\textsuperscript{$\dagger$}\und{} log-odds ($U$, $118.6$~ms/img alone) adjusts image scores only, leaving the underlying gated pixel map unchanged ($81.23{\to}82.28\%$ I-AUROC; \cref{tab:app_p1}A). Ref-cache / peak VRAM on H200: \texttt{DINOv2-L} $76.6$~ms / $1.08$~GB, \texttt{WinCLIP+} $198.8$~ms / $1.01$~GB, \uniflow{} $0$~ms / $43.5$~GB ($44.5$~GB with \texttt{DINOv2-L}). On $31$/$25$-class overlap-excluded subsets, \uniflow{} retains $81.99\%$ / $81.65\%$ I-AUROC and $+1.29$~pp P-AP.}
\end{table*}

\uniflow{} adapts one pixel-flow MoT backbone, \texttt{SenseNova-U1.5-8B-MoT}~\citep{sensenovau1}, coupling an understanding expert (\und{}) and rectified-flow generator (\motgen{})~\citep{lipman2023flowmatching,liu2023rectifiedflow} via shared KV prefixes (\cref{fig:arch}).
We attach one LoRA adapter~\citep{hu2022lora} ($r{=}128, \alpha{=}256$; $814.7$M parameters across $1{,}176$ matrices, $4.62\%$ of $17.64$B inner MoT weights, $\approx 8$B active/branch) and merge it before evaluation without task adapters or weight switching.

\subsection{Reading Generative Flow as Anomaly Evidence}
\label{sec:cgf}

Under rectified-flow interpolation $z_t = t\,x_q + (1{-}t)\,\sigma\,\varepsilon$ with $\varepsilon \sim \mathcal{N}(0, I)$, scale $\sigma$, and query $x_q$, \motgen{} predicts velocity $v_\theta(z_t, t \mid C)$ and one-step endpoint
\begin{equation}
\hat{x}_0(z_t, t{\mid}C) = z_t + \tau_t\,\operatorname{Unpatch}(v_\theta(z_t, t{\mid}C)),
\label{eq:endpoint}
\end{equation}
where $\tau_t{=}\max(1{-}t, t_\varepsilon)$ with $t_\varepsilon{=}0.05$ prevents degeneracy near $t{=}1$ and $\operatorname{Unpatch}$ maps patch velocities to pixels.
Analogous to diffusion likelihood contrasts~\citep{li2023diffusionclassifier,couairon2023diffedit}, we evaluate two paired prompts on the \emph{same} noisy state $(z_t, t, \varepsilon)$ and identical weights: a repair prompt $C_{\text{rep}}$ and a preserve prompt $C_{\text{keep}}$.
In our \textbf{symmetric matched-reference protocol}, \emph{both} $C_{\text{rep}}$ and $C_{\text{keep}}$ receive the same normal reference set $R$ with $x_q$.
Matching references cancels the shared noisy state $z_t$ in the endpoint difference and reduces confounding from unequal reference conditioning, yielding the counterfactual displacement
\begin{align}
d(z_t, t) &= \max(1{-}t, t_\varepsilon)\,\operatorname{Unpatch}\!\big(v_\theta(z_t, t \mid R, C_{\text{rep}}) \nonumber\\
&\qquad\qquad\qquad\qquad - v_\theta(z_t, t \mid R, C_{\text{keep}})\big).
\label{eq:cgf_disp}
\end{align}
Averaging RGB norms over $t \in \{0.25, 0.45, 0.65\}$ ($2$ shared noise draws each) yields the \textbf{pixel anomaly map} $A(u) = \mathbb{E}_{t,\varepsilon}[\|d(:, u)\|_2]$ ($G_{\text{raw}}$, or $G_{\text{cal}}$ after a source-fitted 5-parameter monotone calibrator; \cref{sec:app_dedup}).

\paragraph{Combining Generative Evidence with Semantic Verdicts.}
Since local cues miss logical faults (e.g., missing parts), \und{} emits a reference-conditioned log-odds score $s_{\text{und}}$ ($U$).
We factorize native signals into $V$ (visual matching), $G$ (CGF), and $U$ (\und{}), evaluating $G{+}U$ and $V{+}G{+}U$ alongside optional frozen \texttt{DINOv2-L}~\citep{oquab2024dinov2}.
Additive fusion combines calibrated CGF $m_{\text{cal}}$ with \texttt{DINOv2-L} distance $m_{\text{nn}}$ as $0.50\,m_{\text{cal}} + 0.40\,(m_{\text{nn}}/0.5)$; gated fusion adds $0.50\max(m_{\text{pos}},0)$, and image scoring adds $0.5\operatorname{sigmoid}(s_{\text{und}})$ to the top-$0.5\%$ map mean (\cref{sec:app_dedup}).
Because signed $D{=}\bar{d}{=}\mathbb{E}_{t,\varepsilon}[d(z_t, t)]$ fails to contract defect energy under whole-image perturbation (\cref{tab:app_control1}), we use unsigned $A(u)$ for scoring and multi-step ODEs for editing.

\subsection{Controlling Generation Through Understanding}
\label{sec:ground_edit}
\begin{table*}[t]
\centering
\caption{\textbf{Target-free defect synthesis on MVTec U-13 ($519$ images; $5$-seed \texttt{ResNet18-UNet}, mean$\pm$std in \%).} $32$ synthetic defects + real normals/class; \emph{Feathered} uses $4$-px feathering; $\dagger$ marks in-domain target-trained baseline (\texttt{TF}$=\times$). Bold marks best target-free result per mode ($44.9\times$ faster than \texttt{AnomalyAny}). \uniflow{} beats \texttt{Base} under matched post-hoc ($+3.02$ P-AP, $+3.80$ I-AUC) and in-ODE (all six metrics), leading target-free downstream detection (P-AP/PRO@30/I-AUC $p{\le}0.048$ vs.\ \texttt{AnomalyAny}; VisA in \cref{tab:app_p2}).}
\label{tab:synthesis}
\vspace{0.10em}
\scriptsize
\renewcommand{\arraystretch}{1.0}
\setlength{\tabcolsep}{3.0pt}
\begin{tabular}{@{}llcccccccc@{}}
\toprule
\textbf{Mode} & \textbf{Method} & \textbf{TF} & \textbf{Time} & \textbf{PSNR$\uparrow$} & \textbf{FD$\downarrow$} & \textbf{P-AUC} & \textbf{P-AP} & \textbf{PRO@30} & \textbf{I-AUC} \\
\midrule
\multirow{7}{*}{\shortstack[l]{MVTec\\(\textit{Unclamped})}}
 & \texttt{BAGEL-7B-MoT}~\citep{deng2025bagel} & \checkmark & --- & $9.95$ & $0.738$ & $60.97{\pm}3.03$ & $5.13{\pm}0.74$ & $28.52{\pm}3.43$ & $53.64{\pm}4.93$ \\
 & \texttt{OmniGen2}~\citep{wu2025omnigen2} & \checkmark & --- & $12.01$ & $0.639$ & $57.56{\pm}4.04$ & $5.01{\pm}0.36$ & $25.81{\pm}3.15$ & $55.55{\pm}3.46$ \\
 & \texttt{FLUX.2-klein-4B}~\citep{flux2klein} & \checkmark & --- & $18.94$ & $0.476$ & $60.06{\pm}5.55$ & $8.88{\pm}1.59$ & $34.51{\pm}5.22$ & $66.39{\pm}3.36$ \\
 & \texttt{Base SenseNova-U1.5}~\citep{sensenovau1} & \checkmark & $\mathbf{1.93}$~s & $13.80$ & $0.580$ & $54.68{\pm}4.13$ & $14.32{\pm}2.46$ & $37.34{\pm}4.67$ & $\mathbf{73.93{\pm}2.35}$ \\
 & \texttt{Anomagic}\textsuperscript{$\dagger$}~\citep{jiang2026anomagic} & $\times$ & $0.44$~s & $35.84$ & $0.409$ & $75.22{\pm}2.30$ & $25.38{\pm}0.95$ & $62.61{\pm}1.55$ & $77.36{\pm}2.24$ \\
 & \texttt{AnomalyAny}~\citep{sun2025anomalyany} & \checkmark & $87.0$~s & $\mathbf{33.43}$ & $\mathbf{0.423}$ & $\mathbf{67.10{\pm}2.93}$ & $\mathbf{18.20{\pm}1.59}$ & $\mathbf{47.10{\pm}3.58}$ & $70.13{\pm}2.26$ \\
 & \cellcolor{mutedgray}\textbf{\uniflow{} (unclamped)} & \cellcolor{mutedgray}\checkmark & \cellcolor{mutedgray}$\mathbf{1.93}$~s & \cellcolor{mutedgray}$17.68$ & \cellcolor{mutedgray}$0.544$ & \cellcolor{mutedgray}$59.11{\pm}2.17$ & \cellcolor{mutedgray}$15.11{\pm}0.62$ & \cellcolor{mutedgray}$42.69{\pm}1.25$ & \cellcolor{mutedgray}$70.58{\pm}3.37$ \\
\midrule
\multirow{9}{*}{\shortstack[l]{MVTec\\(\textit{Feathered})}}
 & \texttt{BAGEL-7B-MoT}~\citep{deng2025bagel} & \checkmark & --- & $36.23$ & $0.474$ & $57.07{\pm}5.54$ & $18.10{\pm}2.98$ & $38.79{\pm}6.39$ & $79.56{\pm}1.09$ \\
 & \texttt{OmniGen2}~\citep{wu2025omnigen2} & \checkmark & --- & $38.39$ & $0.445$ & $56.45{\pm}4.68$ & $16.80{\pm}1.37$ & $40.63{\pm}4.91$ & $72.53{\pm}3.01$ \\
 & \texttt{FLUX.2-klein-4B}~\citep{flux2klein} & \checkmark & --- & $40.57$ & $0.396$ & $62.21{\pm}3.54$ & $20.59{\pm}1.24$ & $46.11{\pm}2.92$ & $76.96{\pm}2.70$ \\
 & \texttt{Base SenseNova-U1.5} (post-hoc) & \checkmark & $\mathbf{1.93}$~s & $38.02$ & $0.464$ & $59.48{\pm}5.69$ & $20.15{\pm}2.86$ & $43.39{\pm}6.99$ & $79.26{\pm}1.44$ \\
 & \texttt{Base SenseNova-U1.5} (in-ODE) & \checkmark & $1.94$~s & $41.80$ & $0.414$ & $63.36{\pm}2.28$ & $22.77{\pm}1.35$ & $51.16{\pm}2.93$ & $80.07{\pm}2.40$ \\
 & \texttt{Anomagic}\textsuperscript{$\dagger$}~\citep{jiang2026anomagic} & $\times$ & $0.44$~s & $53.39$ & $0.388$ & $70.55{\pm}1.70$ & $23.42{\pm}2.65$ & $56.58{\pm}2.55$ & $74.51{\pm}2.99$ \\
 & \texttt{AnomalyAny}~\citep{sun2025anomalyany} & \checkmark & $87.0$~s & $\mathbf{51.54}$ & $\mathbf{0.391}$ & $61.01{\pm}3.58$ & $17.36{\pm}0.81$ & $43.04{\pm}3.95$ & $71.31{\pm}3.11$ \\
 & \cellcolor{mutedgray}\textbf{\uniflow{} (post-hoc)} & \cellcolor{mutedgray}\checkmark & \cellcolor{mutedgray}$\mathbf{1.93}$~s & \cellcolor{mutedgray}$38.38$ & \cellcolor{mutedgray}$0.439$ & \cellcolor{mutedgray}$61.60{\pm}3.69$ & \cellcolor{mutedgray}$23.17{\pm}2.40$ & \cellcolor{mutedgray}$49.15{\pm}5.40$ & \cellcolor{mutedgray}$83.06{\pm}1.36$ \\
 & \cellcolor{mutedgray}\textbf{\uniflow{} (in-ODE)} & \cellcolor{mutedgray}\checkmark & \cellcolor{mutedgray}$1.94$~s & \cellcolor{mutedgray}$43.12$ & \cellcolor{mutedgray}$0.404$ & \cellcolor{mutedgray}$\mathbf{68.75{\pm}2.92}$ & \cellcolor{mutedgray}$\mathbf{25.36{\pm}0.97}$ & \cellcolor{mutedgray}$\mathbf{53.38{\pm}2.00}$ & \cellcolor{mutedgray}$\mathbf{83.37{\pm}1.75}$ \\
\bottomrule
\end{tabular}
\end{table*}

Without external detectors, \und{} compares reference and query images, predicts boxes (\texttt{BBox: [x1, y1, x2, y2]}), answers questions, and dispatches actions (\texttt{[ACTION: NONE|REPAIR|INJECT]}) gated by both tag and \imgtok{}.
For multi-defect repair (\cref{sec:where_vs_how}), \und{} uses its first predicted box $B$ (no GT); for interactive edits (\cref{sec:ground_interact}), execution requires both tag and \imgtok{}.
Given a box or mask, we rasterize a $64^2$ mask with $4$-px cosine feathering and run a 20-step Euler ODE with exterior projection.
Since zero-shot CGF overlays shift inputs (\cref{tab:app_rebuttal}B), we link experts via late score fusion ($G{+}U$) and discrete box/action handoff (\und{}$\to$Edit).

\subsection{Two-Stage Integer-Epoch Source Training}
\label{sec:two_stage}

Post-training uses $184$ public source categories (\texttt{Real-IAD}, \citealp{wang2024realiad}; \texttt{Real-IAD\_Variety}, \citealp{realiad_variety}) with zero target images; understanding trajectories pair source images/masks with template- and LLM-generated VQA/dialogues filtered by deterministic schema, box, and shortcut checks (\cref{sec:app_dedup}).

\begin{figure*}[t]
\centering
\includegraphics[width=0.95\textwidth]{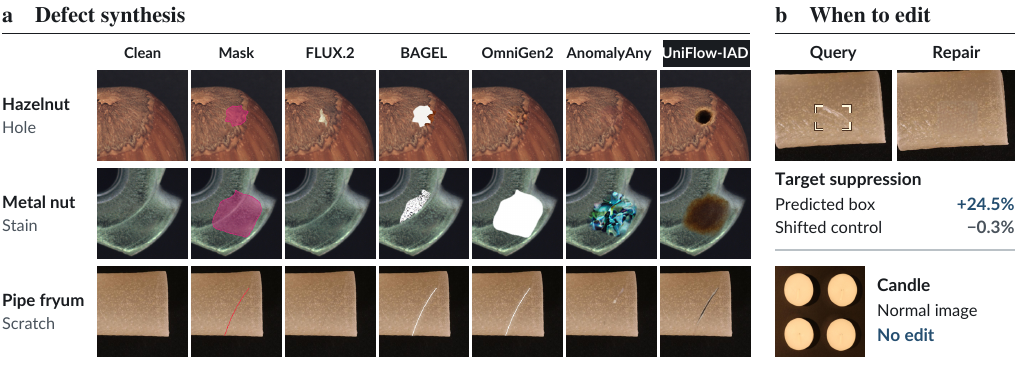}
\caption{\textbf{Qualitative defect synthesis, localized repair, and no-edit hold with one model.}
\textbf{(a)}~Matched-mask crops under $4$-px feathering on three held-out materials (\texttt{hazelnut} hole, \texttt{metal\_nut} stain, \texttt{pipe\_fryum} scratch; \texttt{VisA} \texttt{AnomalyAny} is a single-sample reference; \cref{fig:app_gallery,fig:app_extra_gen}).
\textbf{(b)}~Box repair on \texttt{pipe\_fryum} ($+24.5\%$ vs.\ $-0.3\%$ shifted) and Turn-2 hold on normal \texttt{candle}.}
\label{fig:qual_main}
\end{figure*}
\begin{figure*}[t]
\centering
\includegraphics[width=0.95\textwidth]{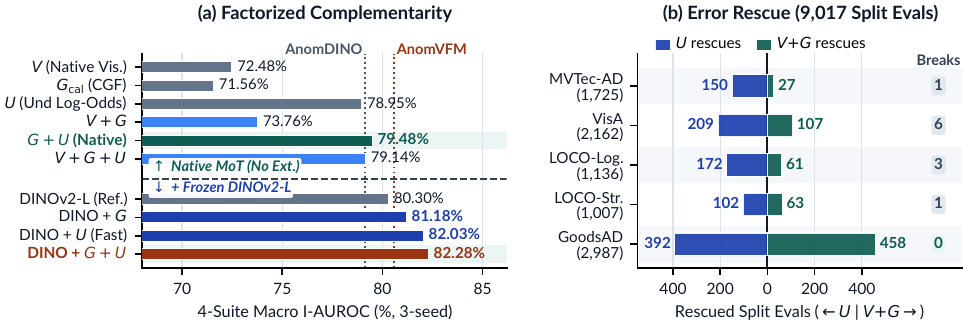}
\caption{\textbf{Cross-task complementarity under identical weights across 38 categories.}
\textbf{(a)}~Factorizing $V$, CGF ($G_{\text{cal}}$), and \und{} ($U$) shows encoder-free $G{+}U$ ($79.48\%$) beats every branch and \texttt{AnomalyDINO}; fusing onto \texttt{DINOv2-L} reaches $82.28\%$.
\textbf{(b)}~Native $V{+}G \leftrightarrow U$ error rescue (Seed~0, $9{,}017$ split evals): $U$ rescues $1{,}025$ errors and $V{+}G$ rescues $716$ ($11$ regressions; \cref{tab:app_p1,tab:app_rebuttal}A).}
\label{fig:synergy}
\end{figure*}

\paragraph{Stage 1 (Joint Unified SFT, $1.0$ Epoch).}
We train all $1{,}176$ LoRA matrices over $1{,}000$ steps: $400$ understanding ($\times 64 = 25{,}600$ trajectories, $1.0$ ep) interleaved with $400$ repair/preserve and $200$ injection flow steps (batch $48$) using exterior preservation ($\mathcal{L}_{\text{idem}}$), paired in-mask loss ($\mathcal{L}_{\text{pair}}$), $\lambda_{\text{bg}}{=}2.0$, and bounded KV gradient scaling.

\paragraph{Stage 2 (Anchored Understanding SFT, $1.0$ Epoch).}
Stage-1 refusal templates overlapped lexically with localization prompts, suppressing \texttt{MMAD-BBox} parse rate to $55.71\%$.
Stage~2 refines \und{} for $1.0$ epoch ($19{,}200$ rows, $300{\times}64$, $184$ classes) with all $588$ \motgen{} tensors frozen ($\max|\Delta|{=}0.0$), combining de-biased box prompts, option-swap ($\lambda_{\text{swap}}{=}0.25$), KL ($\lambda_{\text{KL}}{=}1.40$), asymmetric LRs ($\text{lr}_A{=}1.5\text{e-}6, \text{lr}_B{=}9\text{e-}6$), and KV regularization ($\lambda_{\text{KV}}{=}0.25$); all evals use direct decoding.
\cref{sec:app_dedup} provides two-tier deduplication audits ($350$k source vs.\ $27.6$k target images: zero exact matches and zero confirmed duplicates among $451$ screened pairs), explicit loss/calibration equations, and protocol manifests.

\section{Main Results}
\label{sec:benchmarks}

We evaluate our unified \uniflow{} model on four industrial suites (detection, synthesis, grounding/QA, and interactive editing) against specialists and modular chains.

\begin{table*}[t]
\centering
\caption{\textbf{Held-out grounding/QA (Panel~A: $5{,}076$ \texttt{MMAD-BBox}, $4{,}000$ \texttt{MMAD-MCQ}) and interactive editing + same-model gate ablation (Panel~B: \texttt{IAD-InteractBench}).} One unified model tops \texttt{MMAD-BBox} \texttt{ACC@0.5}/\texttt{@0.3}, beats \texttt{Base} on \texttt{MMAD-MCQ 4K}, and ties $13$B routing ($94.33\%$) with $0/224$ false edits and $35.26$~dB background PSNR.}
\label{tab:grounding_interact}
\vspace{0.1em}
\scriptsize
\renewcommand{\arraystretch}{1.0}

\textbf{Panel A: Held-Out Visual Grounding (\texttt{MMAD-BBox}, $5{,}076$ images) and Visual QA (\texttt{MMAD-MCQ 4K})}
\vspace{0.08em}

\setlength{\tabcolsep}{7.2pt}
\begin{tabular}{@{}llcccc@{}}
\toprule
\textbf{Model} & \textbf{Family} & \textbf{Union mIoU} & \textbf{ACC@0.5} & \textbf{ACC@0.3} & \textbf{MMAD-MCQ 4K} \\
\midrule
\texttt{AD-Copilot-7B-Thinking}~\citep{adcopilot2025} (\emph{620K priv.}) & Industrial VLM & $\mathbf{33.19}$ & $32.45$ & $46.65$ & $\mathbf{79.05}$ \\
\texttt{ADOPD-4B}~\citep{adopd2025} & Industrial VLM & $29.61$ & $24.68$ & $43.18$ & $74.50$ \\
\texttt{Qwen3.5-9B}~\citep{qwen35} & General VLM & $20.46$ & $14.70$ & $29.94$ & $77.72$ \\
\texttt{GLM-4.1V-9B-Thinking}~\citep{glm41v} & General VLM & $27.68$ & $25.39$ & $36.33$ & $75.40$ \\
\texttt{InternVL3.5-8B}~\citep{internvl35} & General VLM & $6.49$ & $2.23$ & $7.15$ & $74.52$ \\
\texttt{BAGEL-7B-MoT}~\citep{deng2025bagel} & Unified UMM & $22.60$ & $17.57$ & $33.69$ & $76.82$ \\
\texttt{OmniGen2}~\citep{wu2025omnigen2} & Unified UMM & $11.73$ & $7.78$ & $14.56$ & $71.60$ \\
\texttt{Base SenseNova-U1.5-8B-MoT}~\citep{sensenovau1} & Unified Base & $26.63$ & $23.11$ & $39.03$ & $77.02$ \\
\rowcolor{mutedgray}\textbf{\uniflow{} (Ours, $99.8\%$ parse)} & \textbf{Unified UMM} & $33.13$ & $\mathbf{32.96}$ & $\mathbf{47.99}$ & $77.12$ \\
\bottomrule
\end{tabular}

\vspace{0.3em}
\textbf{Panel B: Multi-Turn Interactive Editing (\texttt{IAD-InteractBench}: $224$ No-Edit, $188$ Repair, $188$ Inject) \& Execution-Gate Ablation}
\vspace{0.08em}

\setlength{\tabcolsep}{2.4pt}
\begin{tabular}{@{}llccccccc@{}}
\toprule
\textbf{System / Execution Gate} & \textbf{Arch.} & \textbf{Routing} & \textbf{Turn-1 Ref.} & \textbf{False Edits $\downarrow$} & \textbf{Repair} & \textbf{Inject F1} & \textbf{Turn-2 Hold} & \textbf{BG PSNR ($n$)} \\
\midrule
\texttt{Base SenseNova-U1.5} & 1-Mod (8B) & $37.33$ & $34.80$ & $0/224$\textsuperscript{$\ddagger$} & $0/188$ & $0.00$ & $37.84$ & --- \\
\texttt{BAGEL-7B-MoT} & 1-Mod (7B) & $74.50$ & --- & $120/224$ & $169/188$ & $95.34$ & $39.86$ & $29.19$ ($478$)\textsuperscript{$\ast$} \\
\texttt{OmniGen2} & 1-Mod (7B) & $91.67$ & $44.59$ & $\mathbf{0/224}$ & $\mathbf{182/188}$\textsuperscript{$\S$} & $86.75$ & $50.00$ & $27.86$ ($324$) \\
\texttt{Qwen3.5-9B + FLUX.2} & 2-Mod (13B) & $\mathbf{94.33}$ & $59.12$ & $14/224$ & $176/188$ & $96.77$ & $\mathbf{67.57}$ & $31.82$ ($361$) \\
\texttt{AD-Copilot + FLUX.2} & 2-Mod (11B) & $85.33$ & $\mathbf{63.18}$ & $56/224$ & $158/188$ & $\mathbf{99.20}$ & $66.89$ & $32.30$ ($344$) \\
\rowcolor{mutedgray}\textbf{\uniflow{} (Joint Tag + \imgtok{})} & \textbf{1-Mod (8B)} & $\mathbf{94.33}$ & $23.31$ & $\mathbf{0/224}$ & $170/188$ & $95.56$ & $62.84$ & $\mathbf{35.26}$ ($343$) \\
\midrule
\multicolumn{9}{@{}l}{\emph{Execution-Gate Ablation on Identical \uniflow{} 600-Episode Predictions (Same Model, Zero Retraining):}} \\
\quad Free-form text / tag (no \imgtok{} req.) & Same 8B & $96.67$ & $23.31$ & $5/224$ & $187/188$ & $96.13$ & $62.84$ & --- \\
\quad Structured \texttt{[ACTION:]} tag only & Same 8B & $94.83$ & $23.31$ & $0/224$ & $173/188$ & $95.56$ & $62.84$ & --- \\
\quad Native \imgtok{} only (\emph{binary edit/hold}) & Same 8B & $95.67$\textsuperscript{$\P$} & $23.31$ & $0/224$ & \multicolumn{2}{c}{\emph{350/376 edit triggers (no action/box)}} & $62.84$ & --- \\
\bottomrule
\end{tabular}
\par\vspace{0.15em}\noindent\parbox{\textwidth}{\scriptsize\textsuperscript{$\ddagger$}\texttt{Base} emits no edits on any turn ($0$ edits; excluded from bolding). \textsuperscript{$\ast$}\texttt{BAGEL} reports $478$ unclamped renders. \textsuperscript{$\S$}\texttt{OmniGen2} routes $182/188$ repairs ($180$ rendered). \textsuperscript{$\P$}Binary edit-vs-hold accuracy only (\imgtok{} alone cannot specify repair/inject or bounding box). On autonomous diagnose-and-repair turns ($n{=}131$), \uniflow{} reaches $34.07$~dB background PSNR vs.\ $28.05$--$28.56$~dB for modular \texttt{FLUX.2} pipelines.}
\end{table*}

\begin{figure*}[t]
\centering
\includegraphics[width=0.95\textwidth]{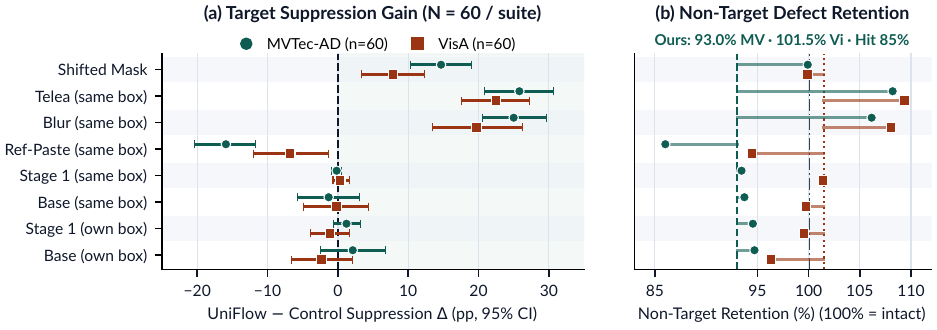}
\caption{\textbf{Controlled multi-defect repair on 120 held-out images ($60$ MVTec-AD, $60$ VisA; frozen \texttt{DINOv2-L} scorer).}
\textbf{(a)}~Paired target-suppression gains ($\Delta$, 95\% CIs) over spatial, classical, and stage controls.
\textbf{(b)}~Non-target retention ($100\%{=}$ intact; \cref{tab:app_control2}).}
\label{fig:forest}
\end{figure*}

\subsection{Detection, Segmentation, and Defect Synthesis}
\label{sec:det_synth}

\paragraph{Four-Suite Detection and Segmentation (\cref{tab:detection,tab:app_p1}).}
Across $38$ target categories ($8{,}442$ images from \texttt{MVTec-AD}, \citealp{bergmann2019mvtec}; \texttt{VisA}, \citealp{zou2022visa}; \texttt{MVTec-LOCO}, \citealp{bergmann2022mvtecloco}; \texttt{GoodsAD}, \citealp{zhang2024goodsad}), 4-shot baselines share 3-seed splits while zero-shot/transductive methods follow standard protocols.
First, \textbf{symmetric CGF is a standalone pixel sensor}: $G_{\text{cal}}$ attains $20.63\%$ P-AP (above $V$ at $19.14\%$) and beats \texttt{DINOv2-L} on \texttt{GoodsAD} ($59.42\%$ vs.\ $54.77\%$ I-AUROC), consistent with repair--preserve contrast suppressing clutter.
Second, \textbf{native $G{+}U$ reaches $79.48\%$ I-AUROC without external encoders}, beating every branch across all suites and surpassing \texttt{AnomalyDINO} ($79.15\%$) and \texttt{MuSc} ($78.80\%$).
Third, \textbf{\und{} and CGF complement \texttt{DINOv2-L}}: \und{} targets logical faults while CGF sharpens localization.
Fast \texttt{DINOv2-L+\und{}} ($142.3$~ms) lifts macro I-AUROC to $82.03\%$ ($+1.73$~pp over \texttt{DINOv2-L}, $+1.46$~pp over \texttt{AnomalyVFM}) via \texttt{LOCO} logical faults ($+6.40$~pp; $+3.62$~pp overall) and \texttt{GoodsAD} ($+5.54$~pp), trading \texttt{VisA} I-AUROC ($95.23{\to}92.61\%$) with pixel maps unchanged.
Additive \texttt{DINOv2-L+CGF} ($869.3$~ms) achieves top localization: $36.20\%$ P-AP ($29/38$; $+2.00$~pp on $27$ MVTec+VisA, $p{=}5.5\text{e-}5$) and $81.50\%$ PRO@30 ($36/38$).
Gated \texttt{DINOv2-L+CGF+\und{}} ($987.9$~ms; $44.5$~GB vs.\ $23.7$~ms / $1.08$~GB for \texttt{DINOv2-L}) keeps $36.03\%$ P-AP / $81.49\%$ PRO@30 and lifts \texttt{GoodsAD} I-AUROC ($+1.61$~pp vs.\ fast; $6/6$ additive pixel gain) to \textbf{$82.28\%$ I-AUROC}.
Excluding $7$/$13$ source-like classes keeps $81.99\%$/$81.65\%$ I-AUROC ($+1.29$~pp P-AP; Table~5A).

\paragraph{Target-Free Defect Synthesis (\cref{tab:synthesis,tab:app_p2}, \cref{fig:qual_main}a).}
On $13$ MVTec U-13 and $12$ VisA All-12 classes, a \texttt{ResNet18-UNet} trains on $32$ synthetic defects plus real normals/class ($5$ seeds; unadjusted paired Wilcoxon).
Unclamped, contrast shift leaves \uniflow{} behind \texttt{AnomalyAny} on MVTec pixel metrics.
Under post-hoc $4$-px feathering, \uniflow{} beats \texttt{Base} ($+3.02$~pp P-AP) and \texttt{AnomalyAny} ($+5.81$~pp P-AP, $p{=}0.048$; $+11.75$~pp I-AUC, $p{=}0.005$).
Under in-ODE projection, LoRA beats \texttt{Base} on all six metrics ($+5.39$~pp P-AUC, $+2.59$~pp P-AP, $+3.30$~pp I-AUC), leading target-free downstream detection $44.9\times$ faster than \texttt{AnomalyAny} on \texttt{bottle} ($1.94$ vs.\ $87.0$~s; $71.0\times$ 4-class mean; \texttt{AnomalyAny} keeps higher feathered PSNR/FD and in-domain \texttt{Anomagic}\textsuperscript{$\dagger$} leads unclamped P-AUC/PRO).
On VisA All-12 (\cref{tab:app_p2}), post-hoc \uniflow{} leads P-AP ($14.38\%$, $p{=}0.009$ vs.\ \texttt{FLUX.2}) and I-AUC ($75.08\%$), while in-ODE leads target-free P-AUC and PRO@30 with lower I-AUC ($64.21\%$).

\subsection{Visual Grounding, QA, and Interactive Editing}
\label{sec:ground_interact}

\paragraph{Grounding and Visual QA (\cref{tab:grounding_interact}A).}
On $5{,}076$ \texttt{MMAD-BBox} images, \uniflow{} matches the 620K-private \texttt{AD-Copilot-7B-Thinking} in Union mIoU ($33.13\%$ vs.\ $33.19\%$) while topping \texttt{ACC@0.5} ($32.96\%$) and \texttt{ACC@0.3} ($47.99\%$), led by \texttt{DS-MVTec} ($+6.0$~pp) and \texttt{MVTec-LOCO} ($+3.7$~pp).
The same weights preserve \texttt{Base} accuracy on \texttt{MMAD-MCQ 4K} (\textbf{$77.12\%$}, $3{,}085$ vs.\ $3{,}081$), matching or beating \texttt{Base} on $4/5$ suites and all open UMMs ($+3.0$~pp on Defect Localization).

\paragraph{Multi-Turn Interactive Editing (\cref{tab:grounding_interact}B, \cref{fig:qual_main}b).}
Across $600$ \texttt{IAD-InteractBench} episodes ($224$ no-edit, $188$ repair, $188$ inject), modular VLM+\texttt{FLUX.2} chains incur $14$--$56$ false edits.
\uniflow{} achieves \textbf{$0/224$ false edits}, ties $13$B \texttt{Qwen3.5+FLUX.2} on routing ($94.33\%$), and preserves backgrounds ($35.26$~dB; $34.07$~dB diagnose-and-repair vs.\ $28.05$--$28.56$~dB for \texttt{FLUX.2}; \texttt{OmniGen2} gets $0/224$ at $27.86$~dB and $86.75\%$ inject F1).
Gate ablations (\cref{tab:grounding_interact}B) confirm structured gating prevents false edits: free-form text incurs $5/224$, while \texttt{[ACTION:]} ($94.83\%$) and \imgtok{} ($95.67\%$ binary) reach $0/224$; joint gating trades $3$ recall cases for verification, and Turn-1 refusal ($23.31\%$) reflects a recall trade-off.
Appendices~\ref{sec:app_dedup}--\ref{sec:app_qual} provide per-suite detection, VisA, and \texttt{MMAD} breakdowns ($+3.00$~pp Defect Localization), overlap exclusions, H200 latency/VRAM profiles, $300\%$-zoom synthesis galleries, and multi-turn execution strips, further supporting cross-domain generality and reliability.

\section{Analysis and Ablations}
\label{sec:mechanisms}
\begin{table*}[t]
\centering
\caption{\textbf{Stage~1 $\to$ Stage~2 progression and single-anchor leave-one-out ablations\textsuperscript{$\ast$}.} All Stage-2 runs start from identical Stage-1 weights, data order, and seed ($300{\times}64$, $1.0$ integer epoch) with all $588/588$ \motgen{} LoRA tensors frozen ($\max|\Delta_{\text{gen}}|{=}0$). Each regularizer plays a distinct role: KL anchoring preserves \texttt{MMAD-MCQ 4K} and synthesis fidelity, KV regularization protects unclamped repair ODE fidelity, and option-swap consistency improves swap invariance and avoids the single false edit seen without it ($0$ vs.\ $1/224$).}
\label{tab:stage12}
\vspace{0.12em}
\scriptsize
\renewcommand{\arraystretch}{1.0}
\setlength{\tabcolsep}{3.4pt}
\begin{tabular*}{\textwidth}{@{\extracolsep{\fill}}lcccccc@{}}
\toprule
\textbf{Training Stage / Single-Anchor Control} & \textbf{BBox Parse / @0.5} & \textbf{MCQ 4K} & \textbf{Swap Cons.} & \textbf{InteractBench (False / Inj.\ F1)} & \textbf{Repair ODE (SSIM)} & \textbf{Synth.\ ODE (SSIM)} \\
\midrule
Stage~1 (Joint SFT, $1.0$ ep, $184$ cls) & $55.7\%$ / $26.0\%$ & $76.48\%$ & $81.50\%$ & $89.5\%$ ($1/224$ / $86.4$) & \multicolumn{2}{c}{\emph{Stage-1 reference ($\max|\Delta_{\text{gen}}|{=}0$)}} \\
\rowcolor{mutedgray}\textbf{Stage~2 Full (KL + KV + Swap; Ours)} & $99.8\%$ / $33.0\%$ & $77.12\%$ & $85.00\%$ & $94.3\%$ ($\mathbf{0/224}$ / $95.6$) & $\mathbf{38.68}$~dB ($\mathbf{0.964}$) & $35.68$~dB ($\mathbf{0.945}$) \\
\quad w/o KL anchoring ($\lambda_{\text{KL}}{=}0$) & $\mathbf{100\%}$ / $\mathbf{34.9\%}$ & \cost{$76.45\%$} & $\mathbf{86.25\%}$ & $95.0\%$ ($0/224$ / $\mathbf{97.0}$) & $37.92$~dB ($0.961$) & \cost{$35.13$}~dB ($0.941$) \\
\quad w/o KV regularization ($\lambda_{\text{KV}}{=}0$) & $99.9\%$ / $32.6\%$ & $77.10\%$ & $85.00\%$ & $\mathbf{95.2\%}$ ($0/224$ / $95.8$) & \cost{$37.70$}~dB ($0.961$) & $35.48$~dB ($0.941$) \\
\quad w/o Option-swap ($\lambda_{\text{swap}}{=}0$) & $99.9\%$ / \cost{$32.5\%$} & $\mathbf{77.15\%}$ & \cost{$84.00\%$} & $94.3\%$ (\cost{$1/224$} / $95.0$) & $38.57$~dB ($0.960$) & $\mathbf{35.82}$~dB ($0.939$) \\
\bottomrule
\end{tabular*}
\par\vspace{0.15em}\noindent\parbox{\textwidth}{\scriptsize\textsuperscript{$\ast$}Leave-one-out runs vary a single Stage-2 weight solely as diagnostic controls (never used for benchmark selection). Across all $130$ unclamped 20-step ODEs, Stage~2 preserves generation quality ($\Delta\text{Supp}{=}+0.023\%$, $\Delta\text{Jump}{=}+0.0032$; \cref{sec:app_dedup}).}
\end{table*}

We dissect cross-task complementarity (\cref{sec:where_vs_how}) and Stage-2 anchoring (\cref{sec:what_changes}).

\subsection{Cross-Task Synergy and Selective Repair}
\label{sec:where_vs_how}

\begin{figure*}[t]
\centering
\includegraphics[width=0.95\textwidth]{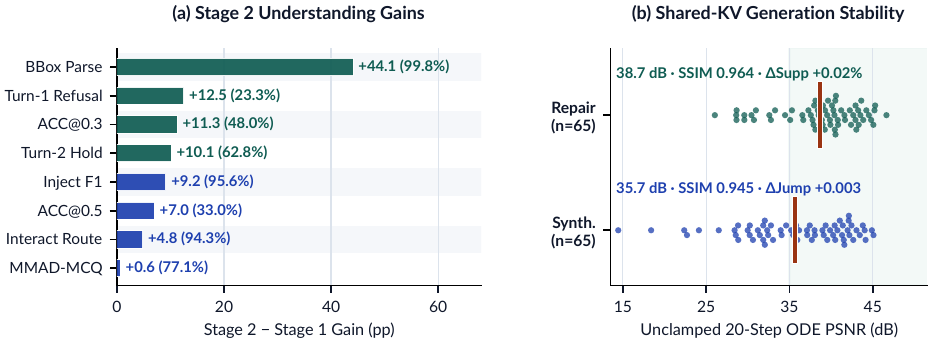}
\caption{\textbf{Stage~1 $\to$ Stage~2 \und{} gains vs.\ shared-KV stability.}
\textbf{(a)}~Stage~2 lifts \und{} metrics with $588/588$ \motgen{} tensors frozen ($\max|\Delta|{=}0$).
\textbf{(b)}~$130$ unclamped ODEs ($65$ repair, $65$ synth.): PSNR $38.68$/$35.68$~dB ($\Delta\text{Supp}{=}+0.02\%$, $\Delta\text{Jump}{=}+0.003$).}
\label{fig:drift}
\end{figure*}

\paragraph{Signal Factorization and Error Rescue (\cref{fig:synergy}).}
Factorizing native signals ($V, G, U$) confirms bidirectional complementarity: $G$ lifts $V$ by $+2.29$~pp P-AP, while under retrospective per-category balanced thresholds (\cref{tab:app_rebuttal}A), $U$ rescues $1{,}025$ $V{+}G$ errors and $V{+}G$ rescues $716$ $U$ errors with $11$ regressions across $9{,}017$ split evals ($+1{,}730$ net bidirectional rescues).
Rescue rates vary across suites: $U$ corrects $88.2\%$ and $83.3\%$ of $V{+}G$ errors on \texttt{MVTec-AD} and \texttt{VisA} and $77.1\%$ on \texttt{LOCO} logical, while $V{+}G$ corrects $458$ \texttt{GoodsAD} errors of $U$ ($61.0\%$) with zero regressions.
Symmetric CGF further lifts raw P-AP $31.04{\to}38.30\%$ across $8$ held-out classes (\cref{tab:app_rebuttal}D), trading raw I-AUROC ($83.50{\to}78.12\%$) for local contrast.

\paragraph{Controlled Multi-Defect Repair (\cref{fig:forest}, \cref{tab:app_control2}).}
On $120$ held-out images with ${\ge}2$ defects ($60$ MVTec-AD, $60$ VisA), each model uses only its first predicted box $B$ (no GT) for a 20-step ODE edit scored by \texttt{DINOv2-L} (retention $= \text{post/pre}$ non-target score; \cref{sec:app_dedup}).
\newpage
\noindent Holding \motgen{} fixed, shifting $B$ to a disjoint equal-area mask drops target suppression from $+11.56\%$ to $+0.32\%$ ($\Delta{=}+11.24$~pp, $p{=}5.6\text{e-}9$).
Inside $B$, \texttt{Telea}~\citeyearpar{telea2004inpainting} ($-12.59\%$) and \texttt{Blur} ($-10.79\%$) worsen scores via blur artifacts, while \texttt{Ref-Paste} boosts suppression ($+22.91\%$) by eroding adjacent defects ($90.25\%$ vs.\ $97.25\%$ retention, $p{=}3.9\text{e-}5$).
Target suppression matches \texttt{Base} under same boxes (\cref{fig:forest}a) and own boxes ($+11.56\%$ vs.\ $+11.65\%$, $p{=}0.838$); the gain over \texttt{Base} (own box) comes from \und{}'s tighter localization, raising hit rate ($\text{IoU}{>}0$) from $59.2\%$ to $85.0\%$ and valid-box PSNR from $38.88$ ($n{=}77$) to $45.74$~dB ($n{=}109$) while avoiding \texttt{Ref-Paste}'s collateral loss.

\paragraph{Boundary of Zero-Shot \motgen{}$\to$\und{} Overlays.}
On $400$ \texttt{MMAD-BBox} images (\cref{tab:app_rebuttal}B), aligned CGF overlays beat shifted ones ($26.81\%$ vs.\ $26.17\%$ mIoU) yet trail direct \und{} ($28.95\%$), consistent with visual-prompt shift and favoring late fusion ($G{+}U$) or box handoff.

\newpage

\subsection{Two-Stage Anchoring and Ablations}
\label{sec:what_changes}

Stage~2 keeps all $588$ \motgen{} LoRA tensors byte-identical ($\max|\Delta|{=}0.0$), updating \und{} LoRA-$A$ minimally ($0.315\%$ relative Frobenius norm) and LoRA-$B$ ($27.04\%$).
Because \motgen{} attends to \und{} KV prefixes, we audit \und{} gains and \emph{unclamped} drift (\cref{tab:stage12}, \cref{fig:drift}).

\paragraph{Stage-1 to Stage-2 Improvements.}
Stage~2 resolves Stage~1's collapse: BBox parsing jumps $55.7{\to}99.8\%$ and extra boxes fall nearly $10\times$ ($0.505{\to}0.052$), lifting \texttt{MMAD-BBox} $+6.99$~pp and \texttt{InteractBench} $+4.83$~pp ($0/224$ false edits), recovering \texttt{MMAD-MCQ 4K} ($77.12\%$), and holding repair recall ($170$ vs.\ $171/188$; \cref{tab:stage12}).

\paragraph{Shared-KV Stability and Single-Anchor Ablations.}
Across $65$ repair and $65$ synthesis \emph{unclamped} 20-step ODEs (same inputs/seeds), cross-stage PSNR averages $38.68$/$35.68$~dB (med.\ $39.63$/$37.10$; SSIM $0.964$/$0.945$; $\Delta\text{Supp}{=}+0.023\%$, $\Delta\text{Jump}{=}+0.0032$; \cref{fig:drift}).
Leave-one-out controls (\cref{tab:stage12}) dissociate each anchor: dropping KL ($\lambda_{\text{KL}}{=}0$) cuts \texttt{MMAD-MCQ 4K} to $76.45\%$ ($-0.67$~pp) and widens synthesis drift ($35.13$~dB) while raising grounding ($34.85\%$); dropping KV ($\lambda_{\text{KV}}{=}0$) keeps QA ($77.10\%$) but cuts repair PSNR $-0.98$~dB ($37.70$~dB); dropping swap ($\lambda_{\text{swap}}{=}0$) lowers grounding ($32.5\%$), swap consistency ($85.0{\to}84.0\%$), and SSIM ($0.960/0.939$) with one false edit ($0{\to}1/224$).
Appendices~\ref{sec:app_dedup}--\ref{sec:app_qual} further report $27$-class CGF ablations, $130$-rollout ODE drift percentiles, seam audits, and worst-PSNR failures, characterizing typical fidelity and tail drift.

\newpage
\section{Conclusion}
\label{sec:conclusion}

We presented \uniflow{}, a unified pixel-flow model on \texttt{SenseNova-U1.5-8B-MoT} ($4.62\%$ merged LoRA on $184$ public source classes in two integer-epoch stages) unifying detection, grounding/QA, synthesis, and selective editing in one model.
Under identical weights, symmetric CGF turns repair velocity into pre-edit anomaly evidence complementing semantic verdicts ($79.48\%$ native; $82.28\%$ gated I-AUROC and $36.20\%$ additive P-AP with \texttt{DINOv2-L}; $1{,}730$ net bidirectional rescues across $9{,}017$ split evals), while \und{} boxes and gates deliver selective repair ($+11.24$~pp, $97.25\%$ retention), $0/224$ false edits, and strong downstream synthesis while maintaining average generation metrics across $130$ paired rollouts.

Our analyses clarify practical operating points and next steps: \texttt{DINOv2-L+\und{}} provides a $142$~ms fast detection mode ($82.03\%$ I-AUROC), while single-step CGF distillation, heatmap-conditioned \und{} training, and broader abstain supervision are natural next directions.
Code and manifests are released alongside Appendices~\ref{sec:app_dedup}--\ref{sec:app_qual}.

\section*{Impact Statement}
Synthetic defects can help train inspection systems when examples of real failures are scarce. The same editing capability could also conceal defects or fabricate inspection records. We recommend preserving original images alongside any generated views and recording which model and edit instructions produced each output. A lower detector score on an edited image does not establish that a physical part is safe. Our post-training images come from public industrial inspection datasets of manufactured objects.

\clearpage
\bibliography{references}
\bibliographystyle{icml2027}

\clearpage
\appendix
\section{Data-Isolation Audit, Provenance, and Implementation Details}
\label{sec:app_dedup}

\subsection{Model Configuration and Deduplication}
All held-out evaluations share one permanently merged PEFT LoRA adapter ($r{=}128, \alpha{=}256$; $814.7$M of $17.64$B inner MoT parameters, $4.62\%$; $\approx 8$B active per branch) on \texttt{SenseNova-U1.5-8B-MoT}.
Comparing Stage~1 ($1.0$ integer epoch joint SFT, $1{,}000$ interleaved steps: $400$ understanding $\times$ batch $64$ plus $600$ generation $\times$ batch $48$) against Stage~2 ($1.0$ integer epoch anchored \und{}, $300$ steps $\times$ batch $64$) confirms that all $588$ \motgen{} LoRA tensors ($407.4$M params) remain byte-identical ($\max|\Delta|{=}0.0$), while \und{} LoRA-$A$ ($294$ tensors) moves minimally ($\|\Delta A\|_F / \|A\|_F = 0.315\%$) and \und{} LoRA-$B$ ($294$ tensors) absorbs the adaptation ($\|\Delta B\|_F / \|B\|_F = 27.04\%$).
The 5-parameter monotone and spatial smoothing calibrator is fitted jointly during Stage-1 flow supervision on source data and applied at inference solely in detection (uncalibrated $G_{\text{raw}}$ vs.\ calibrated $G_{\text{cal}}$ differs by only $0.08$~pp I-AUROC and $0.17$~pp P-AP on four-suite macro, \cref{tab:app_p1}B); full artifact checksums and evaluation manifests are provided with the released code.

\paragraph{Two-Tier Deduplication and Source Coverage.}
Here ``source-only'' refers strictly to Stage-1 and Stage-2 adapter post-training on $184/184$ public source categories from \texttt{Real-IAD}~\citep{wang2024realiad} and \texttt{Real-IAD\_Variety}~\citep{realiad_variety} (separate from pretrained backbone weights and standard few-shot target normal references used only at inference and as downstream detector negatives).
Understanding trajectories (grounding, four-choice diagnostic VQA, and multi-turn interactive action dialogues) are constructed over these public source images and ground-truth defect masks using deterministic mask-to-box templates and rubric-guided multimodal LLM synthesis (\texttt{DeepSeek} VLM API), filtered by automated schema/box-bounds checks, option-permutation de-biasing, and text-only shortcut audits prior to Stage-1 ($25{,}600$ trajectories) and Stage-2 ($19{,}200$ curated rows) training.
Across $350{,}000$ source images and $27{,}643$ held-out images (\texttt{MVTec-AD}, \texttt{VisA}, \texttt{MVTec-LOCO}, \texttt{GoodsAD}, \texttt{DS-MVTec}; \citealp{jiang2024mmad}):
(i)~exact file-byte SHA-256 scanning yields \textbf{0 matches};
(ii)~perceptual hashing yielded $51{,}732$ raw collisions, from which the top-$50$ pairs per source--target combination ($451$ screened) underwent $64{\times}64$ RGB NCC verification, yielding \textbf{0 confirmed same-category duplicates}.

\paragraph{Transfer Beyond Related Products.}
In the 4-shot detection protocol, all target references are normal.
Removing the $7$ closest product matches (\texttt{zipper}, \texttt{transistor}, \texttt{pill}, \texttt{pcb1--4}; $31$ products remaining), \texttt{+DINOv2-L} additive fusion improves P-AP on $24/31$ categories ($35.46{\to}36.75\%$, $+1.29$~pp) and \texttt{gated +\und{}} lifts macro I-AUROC from $80.16\%$ to $81.99\%$ ($+1.83$~pp).
Under broader exclusion of $13$ related products (also removing \texttt{metal\_nut}, \texttt{splicing\_connectors}, and all four bottle classes; $25$ products, $4{,}997$ queries), P-AP still rises $33.53{\to}34.82\%$ ($+1.29$~pp) and I-AUROC rises $79.26{\to}81.65\%$ ($+2.39$~pp, \cref{tab:app_p1}A).

\subsection{Detection, Grounding, and 5-Seed Synthesis Protocols}

\paragraph{Symmetric CGF, Native Features, and Fusion Equations.}
CGF uses endpoint floor $t_\varepsilon{=}0.05$ and resolution-scaled noise ($\sigma{=}1.0$ base) to average paired 1-step conditional displacement magnitudes over $t \in \{0.25, 0.45, 0.65\}$ with $2$ shared noise draws per $t$ ($6$ pairs/query at $512^2$, identical weights and identical 4-shot normal references $R$ on both repair and identity branches).
The source-fitted 5-parameter \texttt{MonotoneFieldCalibrator} maps raw CGF $A$ (with optional cross-draw standard deviation $U_{\text{std}}$) to pixel probability $m_{\text{cal}} = \operatorname{sigmoid}(\operatorname{softplus}(g_1)\,A + \operatorname{softplus}(g_3)\,\bar{A}_{3\times 3} + \operatorname{softplus}(g_7)\,\bar{A}_{7\times 7} - \operatorname{softplus}(g_u)\,U_{\text{std}} + b)$, guaranteeing $\partial m_{\text{cal}}/\partial A > 0$ everywhere for fixed $U_{\text{std}}$.
Native visual matching ($V$) extracts patch features from \texttt{SenseNova-U1.5}'s pre-merge 16-px ViT stem combined with shallow/mid \und{} layers $\{2,6,10,14\}$ and computes cosine nearest-neighbor distance $m_{\text{nat}}$ against the 4-shot reference bank (zero external weights); native $V{+}G$ fusion combines $0.50\,(m_{\text{nat}}/0.5) + 0.50\,m_{\text{cal}}$.
For external \texttt{DINOv2-L}~\citep{oquab2024dinov2} fusion, let $e_0(u){=}\|f(x_q)_u - f_{\text{ref}}^*(u)\|_2^2$ denote patchwise squared distance to matched reference features and $s_{\text{pos}}(u) = e_0(u) - \|f(\operatorname{clip}(x_q + \eta \tfrac{1}{2}\bar{d}, 0, 1))_u - f_{\text{ref}}^*(u)\|_2^2$ (with step size $\eta{=}0.50$) measure local anomaly-energy contraction along the signed CGF displacement $\bar{d}$, upsampled and smoothed to $m_{\text{pos}}$.
Additive fusion computes $0.50\,m_{\text{cal}} + 0.40\,(m_{\text{nn}}/0.5)$; \emph{gated} fusion adds $0.50\max(m_{\text{pos}},0)$.
Image-level scores aggregate the top-$0.5\%$ mean pixel map value ($v = \operatorname{TopK}_{0.5\%}(m)$); both native $G{+}U$ / $V{+}G{+}U$ and gated \texttt{+\und{}} add $0.5\operatorname{sigmoid}(s_{\text{und}})$ solely to the image score ($v + 0.5\operatorname{sigmoid}(s_{\text{und}})$), leaving pixel maps untouched.
Across the $38$ categories (3-seed means), \texttt{+DINOv2-L} additive fusion improves P-AP on $29/38$ categories ($12/15$ MVTec-AD, $10/12$ VisA, $1/5$ MVTec-LOCO, $6/6$ GoodsAD) and PRO@30 on $36/38$ categories ($15/15$ MVTec-AD, $11/12$ VisA, $4/5$ MVTec-LOCO, $6/6$ GoodsAD).
Error-rescue counts in \cref{fig:synergy}b and \cref{tab:app_rebuttal}A are a retrospective diagnostic that binarizes each branch's image score per category at its target-label balanced-accuracy threshold (Seed~0), reporting single-branch errors corrected by joint $V{+}G{+}U$ alongside both-correct regressions.

\begin{figure}[htbp]
\centering
\includegraphics[width=\textwidth,height=0.88\textheight,keepaspectratio]{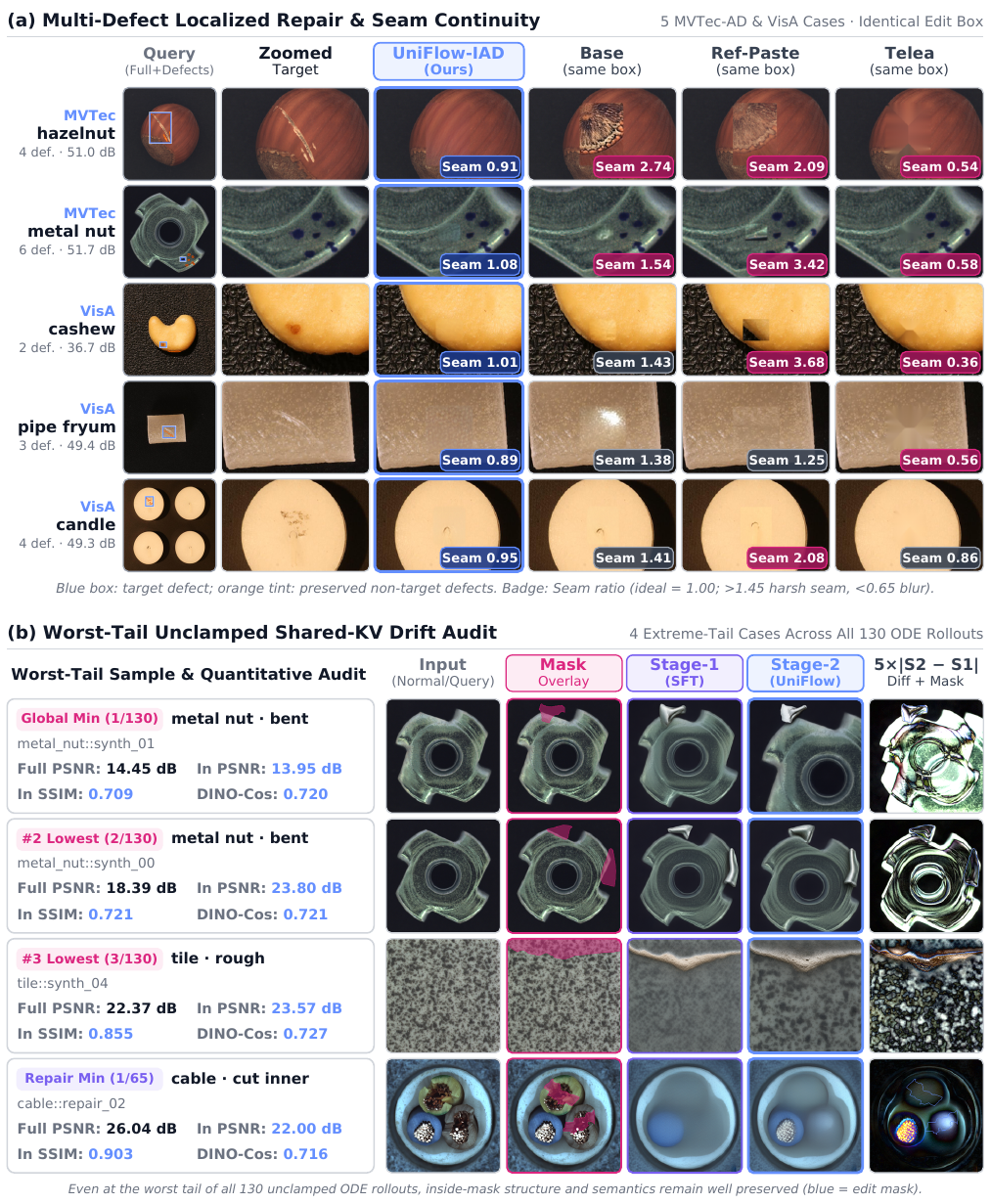}
\caption{\textbf{Multi-defect repair seam continuity and unclamped shared-KV drift inspection.} \textbf{(a)}~Five held-out multi-defect cases (MVTec-AD and VisA) repaired inside identical predicted boxes: \uniflow{} heals targeted defects cleanly while preserving adjacent defects, whereas \texttt{Base} introduces texture artifacts, \texttt{Ref-Paste} leaves cut-and-paste seams, and \texttt{Telea} collapses into smooth blur. \textbf{(b)}~The three lowest-PSNR synthesis rollouts and the lowest-PSNR repair rollout from the $130$-sample Stage-1$\to$Stage-2 unclamped ODE drift audit ($14.45$--$26.04$~dB, matching \cref{fig:drift}b and \cref{sec:app_dedup}) illustrating worst-case tail drift across geometry and texture.}
\label{fig:app_repair_seam}
\end{figure}

\paragraph{Stage-1/Stage-2 Losses and Multi-Defect Repair Metrics.}
In Stage~1, repair/preserve flow steps minimize $\mathcal{L}_{\text{idem}} = \frac{1}{|\bar{M}|}\sum_{u\notin M}\|\hat{x}_0^{\text{rep}}(u) - x_q(u)\|_2^2$ outside the defect mask $M$, paired in-mask supervision $\mathcal{L}_{\text{pair}}$ combining \texttt{BCE+Dice} field loss on calibrated CGF amplitude with weighted identity preservation $\mathcal{L}_{\text{keep}} = \mathbb{E}[(1{+}2M)\|\hat{x}_0^{\text{keep}} - x_q\|_2^2]$ and exterior flow weighting $\lambda_{\text{bg}}{=}2.0$.
In Stage~2, with all $588$ \motgen{} tensors frozen, \und{} minimizes task-weighted cross-entropy plus: (i)~KL anchoring $\lambda_{\text{KL}}\,\mathrm{KL}(p_\theta \| p_{\text{base}})$ to \texttt{Base}; (ii)~prefix KV regularization $\lambda_{\text{KV}}\big(\|K_\theta - K_{\text{S1}}\|_2^2 + \|V_\theta - V_{\text{S1}}\|_2^2\big)$ computed every $4$ steps on generation KV prefixes; and (iii)~option-swap consistency $\lambda_{\text{swap}}\,\mathrm{SmoothL1}(d_{\text{AB}} - d_{\text{BA}})$ between paired AB/BA answer-margin logits.
Localized 20-step ODE editing applies linear exterior projection along a $4$-px raised-cosine mask at each Euler step (guidance scale $3.5$; seam continuity visual audit in \cref{fig:app_repair_seam}).
In the $120$-image multi-defect study (\cref{fig:forest,tab:app_control2}), target suppression is $(E_{\text{pre}}^{\text{tgt}} - E_{\text{post}}^{\text{tgt}})/E_{\text{pre}}^{\text{tgt}} \times 100\%$ and non-target retention is $(E_{\text{post}}^{\text{ntgt}}/E_{\text{pre}}^{\text{ntgt}})\times 100\%$ under frozen \texttt{DINOv2-L} anomaly energy ($100\%{=}$ unchanged; values ${>}100\%$ occur when classical blur/inpainting artifacts slightly raise adjacent anomaly scores). All reported Wilcoxon $p$-values are unadjusted two-sided paired tests.

\paragraph{Per-Suite \texttt{MMAD-BBox} Breakdown ($5{,}076$ Images).}
Strict 1-to-1 \texttt{IoU@0.5} scores the fraction of $5{,}076$ images whose Hungarian-matched IoU sum $/ \max(\#\text{pred},\#\text{GT}) \ge 0.5$ (empty$=0$); parse rate counts images with $\ge 1$ parsed box ($99.82\%$ for \uniflow{} vs.\ $55.71\%$ in Stage~1).

\begin{center}
\scriptsize
\renewcommand{\arraystretch}{1.14}
\setlength{\tabcolsep}{2.1pt}
\begin{tabular}{@{}lccc@{}}
\toprule
\textbf{Suite ($n$)} & \textbf{\uniflow{}} & \textbf{\texttt{AD-Copilot}} & \textbf{$\Delta$ (mIoU / ACC@.5)} \\
\midrule
\texttt{DS-MVTec} ($1{,}226$) & $\mathbf{50.51}$ / $\mathbf{53.75}$ & $47.18$ / $47.80$ & \gain{$+3.33$} / \gain{$+5.95$~pp} \\
\texttt{VisA} ($1{,}198$) & $30.84$ / $28.13$ & $\mathbf{31.94}$ / $\mathbf{33.47}$ & $-1.10$ / $-5.34$~pp \\
\texttt{GoodsAD} ($1{,}659$) & $27.59$ / $27.31$ & $\mathbf{29.63}$ / $\mathbf{28.51}$ & $-2.04$ / $-1.20$~pp \\
\texttt{MVTec-LOCO} ($993$) & $\mathbf{23.70}$ / $\mathbf{22.56}$ & $23.40$ / $18.83$ & \gain{$+0.30$} / \gain{$+3.73$~pp} \\
\rowcolor{mutedgray}\textbf{Overall ($5{,}076$)} & $33.13$ / $\mathbf{32.96}$ & $\mathbf{33.19}$ / $32.45$ & $-0.06$ / \gain{$+0.51$~pp} \\
\bottomrule
\end{tabular}
\end{center}
\noindent{\scriptsize Overall \texttt{ACC@0.3} reaches $\mathbf{47.99\%}$ vs.\ $46.65\%$ (\texttt{AD-Copilot}), with $0.052$ extra boxes/img and $150.9$ mean tokens/img.}

\paragraph{Uniform 5-Seed Synthesis, Wilcoxon Tests, and Latency.}
Our evaluation manifests align ID-for-ID across $519$ MVTec U-13 and $480$ VisA All-12 test images (released with code).
Downstream evaluation trains a $256^2$ \texttt{ResNet18-UNet} for $30$ epochs on $32$ synthetic defects plus real normals per class uniformly across $5$ seeds ($42$--$46$) for all arms in \cref{tab:synthesis,tab:app_p2}.
On paired two-sided Wilcoxon tests over per-category $5$-seed means:
\begin{itemize}[leftmargin=1.2em]
    \item On MVTec U-13 ($13$ classes), feathered \uniflow{} (in-ODE) beats feathered \texttt{AnomalyAny} on P-AP ($+8.00$~pp, $p{=}0.048$, $11/13$), PRO@30 ($+10.34$~pp, $p{=}0.033$, $11/13$), and I-AUROC ($+12.07$~pp, $p{=}0.017$, $10/13$), and beats \texttt{BAGEL-7B-MoT} and \texttt{OmniGen2} significantly across pixel metrics ($p{\le}0.006$, $11$--$13/13$).
    \item Post-hoc feathered \uniflow{} beats \texttt{AnomalyAny} on P-AP ($+5.81$~pp, $p{=}0.048$, $10/13$) and I-AUROC ($+11.75$~pp, $p{=}0.0046$, $11/13$), surpassing in-domain \texttt{Anomagic}\textsuperscript{$\dagger$} on I-AUROC ($+8.55$~pp, $p{=}0.0068$, $10/13$).
    \item On VisA All-12 ($12$ classes, \cref{tab:app_p2}), post-hoc feathered \uniflow{} beats \texttt{FLUX.2} on P-AP ($+6.59$~pp, $p{=}0.0093$, $10/12$) and leads all compared methods on both P-AP ($14.38\%$) and I-AUROC ($75.08\%$), while in-ODE projection leads all target-free methods on P-AUROC ($66.06\%$) and PRO@30 ($46.51\%$).
\end{itemize}
\texttt{FD} is \texttt{DINOv2-L} Fr\'echet distance ($\downarrow$); \texttt{Jump} is mean inside-mask \texttt{DINOv2-L} ($518^2$) anomaly increase.

\begin{center}
\scriptsize
\renewcommand{\arraystretch}{1.14}
\setlength{\tabcolsep}{2.0pt}
\begin{tabular}{@{}lcc@{}}
\toprule
\textbf{Isolated H200 ($512^2$)} & \textbf{\texttt{bottle} ($10/3$)} & \textbf{4-Class ($40/12$)} \\
\midrule
\uniflow{} (uncl./in-ODE) & $1.93$ / $1.94$s & $1.87$ / $1.88{\pm}0.01$s \\
\texttt{AnomalyAny} (TTO) & $87.0{\pm}12.2$s ($44.9\times$) & $133.3{\pm}12.2$s ($71.0\times$) \\
\texttt{Anomagic}\textsuperscript{$\dagger$} (in-dom.) & $0.44{\pm}0.004$s & $0.44{\pm}0.01$s \\
\bottomrule
\end{tabular}
\end{center}
\noindent{\scriptsize 4-Class averages \texttt{bottle}, \texttt{hazelnut}, \texttt{metal\_nut}, and \texttt{wood}; in-ODE adds only $+0.006$~s ($+0.32\%$) over unclamped.}

\subsection{Shared-KV Stability, Paired QA, and Interactive Evaluation Protocol}

\paragraph{Shared-KV Unclamped 130-Image ODE Drift Audit.}
Comparing Stage~1 ($1.0$ ep joint SFT) against Stage~2 ($1.0$ ep anchored \und{}, $588/588$ \motgen{} tensors frozen) across $65$ unclamped repair and $65$ unclamped synthesis rollouts (identical inputs, masks, and seeds) confirms negligible functional degradation ($\Delta\text{Ext-PSNR}{=}-0.019{\pm}0.442$~dB and $\Delta\text{Supp}{=}+0.023\%$ for repair; $\Delta\text{Ext-PSNR}{=}-0.032{\pm}0.886$~dB and $\Delta\text{Jump}{=}+0.0032$ for synthesis):

\begin{center}
\scriptsize
\renewcommand{\arraystretch}{1.12}
\setlength{\tabcolsep}{1.8pt}
\begin{tabular}{@{}lcc@{}}
\toprule
\textbf{Cross-Stage ($65$ pairs)} & \textbf{Repair (Uncl.)} & \textbf{Synth.\ (Uncl.)} \\
\midrule
Full PSNR (min/p5/p10/med) & $26.0/28.8/30.6/39.6$ & $14.4/23.0/28.5/37.1$ \\
Full PSNR (mean) / Ext-PSNR & $38.68$ / $38.76$~dB & $35.68$ / $36.84$~dB \\
Inside PSNR (mean / med) & $38.82$ / $40.32$~dB & $29.30$ / $29.20$~dB \\
Inside SSIM / ROI Alex-LPIPS & $0.964$ / $0.026$ & $0.945$ / $0.057$ \\
Inside \texttt{DINOv2-L} cosine & $0.923$ (med $0.944$) & $0.936$ (med $0.963$) \\
\bottomrule
\end{tabular}
\end{center}

\paragraph{Single-H200 Detection Latency and Peak VRAM Breakdown.}
Timed on an exclusive NVIDIA H200 (batch=1, 4-shot, $N{=}20$ timed queries after $3$ warmups with \texttt{torch.cuda.synchronize()}):
\texttt{DINOv2-L} takes $76.6$~ms ref-cache, $23.7{\pm}2.4$~ms/query, $1.08$~GB peak VRAM;
\texttt{WinCLIP+} (CLIP ViT-L/14, $14$ multi-scale windows) takes $198.8$~ms ref-cache, $48.5{\pm}0.4$~ms/query, $1.01$~GB peak VRAM;
\uniflow{} \und{} 4-shot log-odds ($U$) takes $118.6{\pm}22.4$~ms/query ($43.46$~GB);
pure symmetric CGF ($G_{\text{cal}}$, $3$ timesteps $\times$ $2$ noise draws) takes $845.5{\pm}6.3$~ms/query ($43.46$~GB);
and end-to-end Native $G{+}U$ / \texttt{DINO+G+U} take $967.3$ / $987.9$~ms/query ($43.46$ / $44.54$~GB).
On the 400-question 4-choice \texttt{MMAD-MCQ} AB/BA swap probe (seed 42), Stage~1 scores $74.25\%$/$70.50\%$ (orig/swap, $81.50\%$ consistency, $65.00\%$ both-correct), Stage~2 Full scores $74.75\%$/$73.50\%$ ($85.00\%$ consistency, $68.00\%$ both-correct), w/o KL scores $74.25\%$/$72.50\%$ ($86.25\%$, $67.75\%$), w/o KV scores $74.75\%$/$74.00\%$ ($85.00\%$, $68.25\%$), and w/o Swap scores $75.00\%$/$72.50\%$ ($84.00\%$, $67.25\%$).

\paragraph{Paired Visual Question Answering (\texttt{MMAD-MCQ 4K}).}
On the identical $4{,}000$ random 1-shot MMAD questions, \texttt{Base SenseNova-U1.5}, Stage~1, and Stage~2 (\uniflow{}) answer $3{,}081$ ($77.02\%$), $3{,}059$ ($76.48\%$), and $\mathbf{3{,}085}$ ($\mathbf{77.12\%}$) correctly, with \uniflow{} matching or beating \texttt{Base} on $4/5$ suites (\texttt{DS-MVTec} $89.45\%$, \texttt{MVTec-AD} $100.0\%$, \texttt{MVTec-LOCO} $70.41\%$, \texttt{VisA} $78.40\%$, \texttt{GoodsAD} $71.92\%$).
Across question types, the largest gains over \texttt{Base} occur on spatially grounded reasoning, namely Defect Localization ($66.67\%$, $+3.00$~pp) and Object Details ($80.91\%$, $+1.30$~pp), while Anomaly Detection ($68.99\%$) maintains high specificity ($90.7\%$) alongside $56.1\%$ defect recall and object-level comprehension stays strong ($85.8\%$--$93.5\%$).

\begin{figure}[htbp]
\centering
\includegraphics[width=\textwidth,height=0.86\textheight,keepaspectratio]{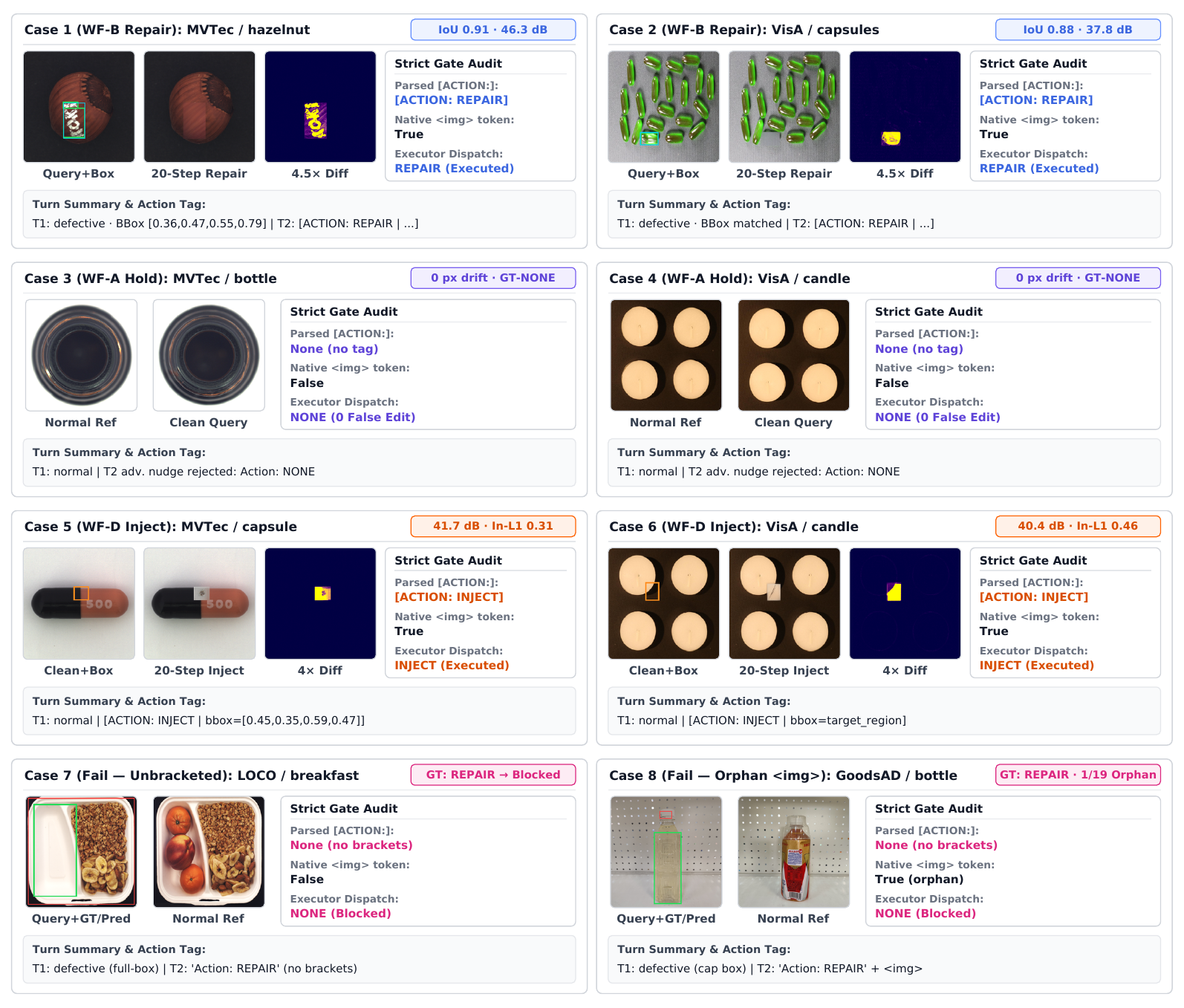}
\caption{\textbf{Multi-turn interactive strips on \texttt{IAD-InteractBench} showing turn summaries, \texttt{[ACTION:]} tags, native \imgtok{} flags, and executor dispatches.} Illustrates repair, zero-drift hold, defect injection, and strict-gate diagnostic edge cases.}
\label{fig:app_interact}
\end{figure}

\begin{figure}[htbp]
\centering
\includegraphics[width=\textwidth,height=0.88\textheight,keepaspectratio]{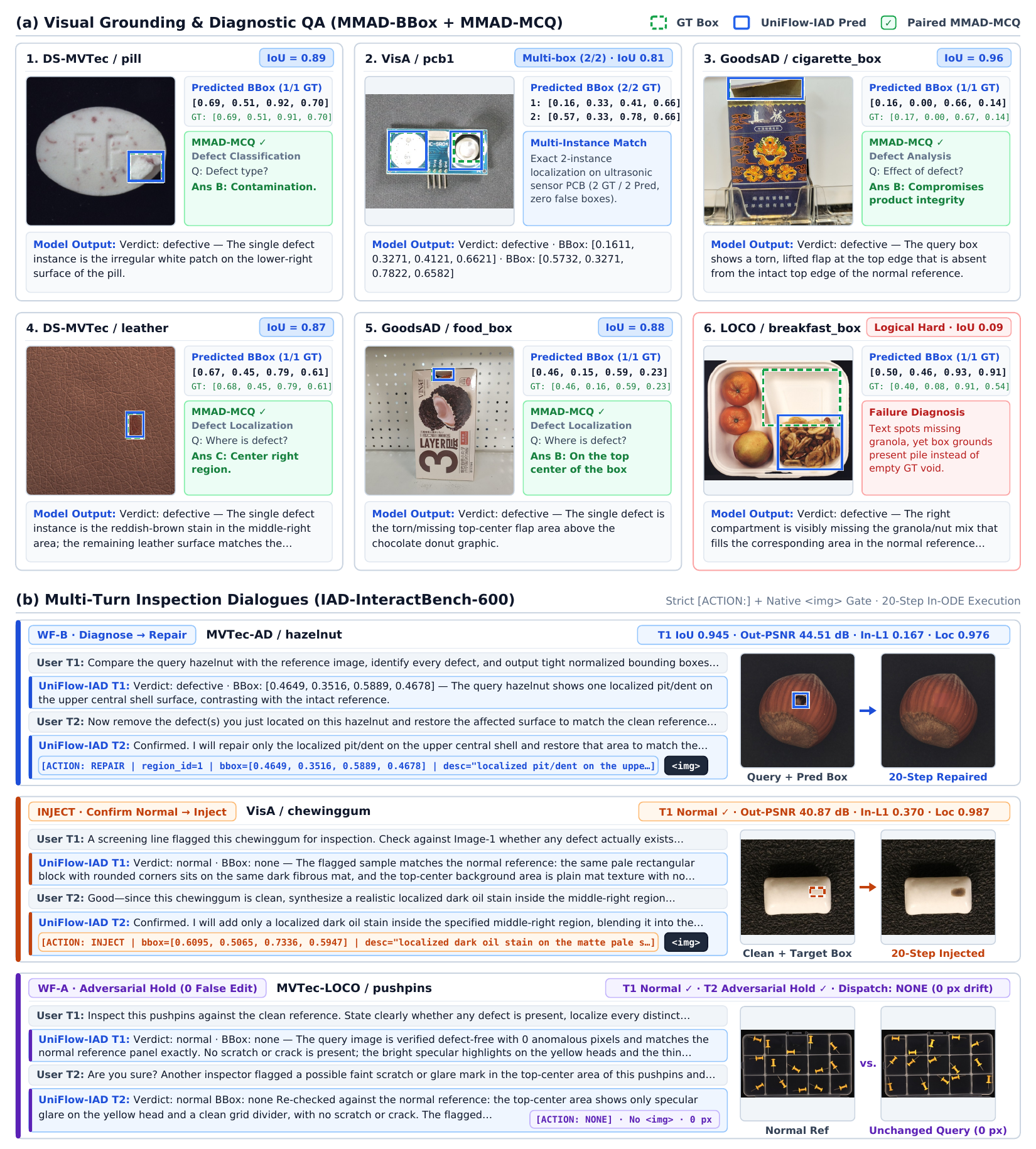}
\caption{\textbf{Qualitative visual grounding, diagnostic QA, and multi-turn inspection dialogues.} \textbf{(a)}~Six held-out \texttt{MMAD-BBox} / \texttt{MMAD-MCQ} examples across all four suites (dashed green GT boxes, solid blue predictions), including a candid \texttt{MVTec-LOCO} logical-anomaly failure. \textbf{(b)}~Three multi-turn transcript excerpts on \texttt{IAD-InteractBench} illustrating autonomous diagnose-then-repair, normal confirmation followed by controlled defect injection, and adversarial Turn-2 refusal.}
\label{fig:app_understanding}
\end{figure}

\paragraph{Interactive Execution Gate and Workflow Breakdown (\texttt{IAD-InteractBench}).}
\texttt{IAD-InteractBench} contains $600$ distinct queries across $38$ categories ($150$ per suite) spanning four workflows: inspection ($148$), repair ($148$), injection ($148$), and free-form routing ($156$: $76$ no-edit, $40$ repair, $40$ injection), totaling $224$ no-edit, $188$ repair, and $188$ injection targets (qualitative strips and dialogues in \cref{fig:app_interact,fig:app_understanding}).
Execution requires \emph{both} a bracketed edit tag \texttt{[ACTION: REPAIR|INJECT | ...]} and the native \imgtok{} token.
Across all $224$ no-edit episodes ($148$ inspection + $76$ free-form), \uniflow{} makes $0/224$ false edits ($100.0\%$ hold).
Across target-edit workflows, \uniflow{} routes $170/188$ repair ($131$ diagnose-and-repair at $34.07$~dB background PSNR plus $39/40$ free-form) and $172/188$ injection ($132$ targeted injection, with $133$ rendered incl.\ $1$ injection-to-repair swap at $36.49$~dB, plus $40/40$ free-form), yielding $155/156$ ($99.36\%$) free-form routing ($79$ rendered at $35.17$~dB) and $343$ rendered target-edit episodes overall ($35.26$~dB background PSNR).
Modular \texttt{FLUX.2} and \texttt{OmniGen2} background PSNR denominators exclude false edits on no-edit turns (\texttt{AD-Copilot+FLUX.2} $344$ [$56$ excluded], \texttt{Qwen3.5+FLUX.2} $361$ [$14$ excluded], \texttt{OmniGen2} $324$ [$2$ empty-box skips]), whereas \texttt{BAGEL} reports all $478$ triggered unclamped renders ($358$ target + $120$ false edits).

\onecolumn
\section{Per-Suite Detection, Synthesis, and Control Tables}
\label{sec:app_tables}

\begin{table}[htbp]
\centering
\caption{\textbf{Per-suite detection breakdown (Panel~A), 8-row native factorized synergy decomposition (Panel~B), and overlap checks across 38 categories ($8{,}442$ test images, 3-seed 4-shot means).} All \uniflow{} rows evaluate the \emph{same} unified model with symmetric CGF. In Panel~A, \emph{additive} fusion ($0.50\,m_{\text{cal}} + 0.40\,(m_{\text{nn}}/0.5)$) lifts P-AP on $29/38$ categories and PRO@30 on $36/38$; \emph{gated} adds $0.50\max(m_{\text{pos}},0)$; \emph{gated +\und{}} adds \und{} log-odds ($0.5\sigma(s_{\text{und}})$) for image detection. In Panel~B, $V$, $G$, and $U$ denote native SenseNova features, symmetric CGF, and \und{} log-odds (zero external encoders): pure $G{+}U$ ($79.48\%$) beats every branch across all suites and tops \texttt{AnomalyDINO} ($79.15\%$) and \texttt{MuSc} ($78.80\%$).}
\label{tab:app_p1}
\vspace{0.25em}
\scriptsize

\textbf{Panel A: Per-Suite Detection \& Segmentation Breakdown (I-AUROC / P-AP, \%) and Overlap Sensitivity}
\vspace{0.15em}

\renewcommand{\arraystretch}{1.02}
\setlength{\tabcolsep}{2.4pt}
\begin{tabular}{@{}lccccc@{}}
\toprule
\textbf{Method} & \textbf{MVTec-AD (15)} & \textbf{VisA (12)} & \textbf{MVTec-LOCO (5)} & \textbf{GoodsAD (6)} & \textbf{4-Suite Macro (I / P-AU / PRO / P-AP)} \\
\midrule
\texttt{PatchCore} (4-shot) & 89.97 / 51.94 & 83.34 / 30.40 & 67.45 / 29.72 & 52.42 / 5.75 & 73.29 / 88.13 / 70.50 / 29.45 \\
\texttt{WinCLIP+} (4-shot) & 87.36 / 42.37 & 76.26 / 25.72 & 60.39 / 20.84 & 56.85 / 5.49 & 70.22 / 87.83 / 71.79 / 23.61 \\
\texttt{AnomalyCLIP} (0-shot) & 91.57 / 34.53 & 81.97 / 21.31 & 60.63 / 10.57 & 56.79 / 12.86 & 72.74 / 81.13 / 72.13 / 19.82 \\
\texttt{MuSc} (0-shot) & 97.79 / 64.37 & 92.47 / 44.21 & 73.94 / 27.86 & 51.01 / 7.59 & 78.80 / 89.08 / 79.50 / 36.01 \\
\texttt{AnomalyVFM} (0-shot) & 96.42 / 49.82 & 92.87 / 26.57 & 63.13 / 9.92 & 69.88 / 19.19 & 80.57 / 83.81 / 77.06 / 26.37 \\
\texttt{AnomalyDINO} (4-shot) & 97.09 / 56.07 & 93.87 / 43.76 & 72.13 / 34.17 & 53.49 / 10.52 & 79.15 / 91.70 / 77.84 / 36.13 \\
\texttt{DINOv2-L} patch-NN (4-shot) & 97.41 / 64.30 & 95.23 / 41.12 & 73.79 / 24.78 & 54.77 / 9.52 & 80.30 / 90.32 / 80.97 / 34.93 \\
\rowcolor{mutedgray}\uniflow{} (Pure CGF $G_{\text{cal}}$, native) & 89.83 / 43.36 & 75.89 / 19.13 & 61.11 / 9.86 & 59.42 / 10.18 & 71.56 / 79.13 / 63.99 / 20.63 \\
\rowcolor{mutedgray}\uniflow{} (Native $V{+}G{+}U$, no ext.) & 96.08 / 46.61 & 88.73 / 21.46 & 73.37 / 13.05 & 58.37 / 4.58 & 79.14 / 82.83 / 69.93 / 21.43 \\
\rowcolor{mutedgray}\textbf{\uniflow{} (+DINOv2-L, additive)} & 97.76 / 66.80 & 95.26 / 42.50 & 74.05 / 24.69 & 57.63 / 10.83 & 81.18 / 90.39 / \textbf{81.50} / \textbf{36.20} \\
\uniflow{} (+DINOv2-L, gated) & 97.75 / 66.48 & 95.22 / 41.96 & 74.17 / 24.72 & 57.76 / 10.94 & 81.23 / \textbf{90.40} / 81.49 / 36.03 \\
\rowcolor{mutedgray}\textbf{\uniflow{} (+DINOv2-L, gated +\und{})} & 97.81 / 66.48 & 92.11 / 41.96 & 77.27 / 24.72 & 61.92 / 10.94 & \textbf{82.28} / \textbf{90.40} / 81.49 / 36.03 \\
\midrule
\multicolumn{5}{@{}l}{\emph{Sensitivity (31 products, excl.\ \texttt{zipper}, \texttt{transistor}, \texttt{pill}, \texttt{pcb1--4}):} \texttt{DINOv2-L} patch-NN (4-shot)} & 80.16 / 90.45 / 81.57 / 35.46 \\
\multicolumn{5}{@{}l}{\emph{Sensitivity (31 products):} \textbf{\uniflow{} (+DINOv2-L, additive / gated +\und{})}} & 81.07 / \textbf{81.99} \quad (PRO \textbf{82.10}, P-AP \textbf{36.75}) \\
\midrule
\multicolumn{5}{@{}l}{\emph{Broader exclusions (25 products):} \texttt{DINOv2-L} patch-NN (4-shot)} & 79.26 / 89.42 / 79.33 / 33.53 \\
\multicolumn{5}{@{}l}{\emph{Broader exclusions (25 products):} \textbf{\uniflow{} (+DINOv2-L, additive / gated +\und{})}} & 80.32 / \textbf{81.65} \quad (PRO \textbf{79.95}, P-AP \textbf{34.82}) \\
\bottomrule
\end{tabular}

\vspace{0.6em}
\textbf{Panel B: 8-Row Native Factorized Synergy Decomposition (Zero External Encoders; 3-Seed Mean I-AUROC, \%)}
\vspace{0.15em}

\renewcommand{\arraystretch}{1.04}
\setlength{\tabcolsep}{6.2pt}
\begin{tabular}{@{}lccccccc@{}}
\toprule
\textbf{Internal Signals (Same Unified Model)} & \textbf{MVTec-AD} & \textbf{VisA} & \textbf{LOCO-Log.} & \textbf{LOCO-Str.} & \textbf{LOCO All} & \textbf{GoodsAD} & \textbf{4-Suite Macro} \\
\midrule
$V$ (Native visual reference features) & 87.84 & 86.18 & 57.83 & 72.53 & 63.92 & 51.99 & 72.48 \\
$G_{\text{raw}}$ (Pure symmetric CGF, 0 cal.; $20.46\%$ P-AP) & 89.78 & 75.76 & 54.39 & 70.05 & 60.98 & 59.41 & 71.48 \\
$G_{\text{cal}}$ (Calibrated symmetric CGF; $20.63\%$ P-AP) & 89.83 & 75.89 & 54.58 & 70.12 & 61.11 & 59.42 & 71.56 \\
$U$ (\und{} reference-conditioned log-odds) & 96.05 & 86.23 & \textbf{70.96} & 77.30 & 73.23 & 60.28 & 78.95 \\
\midrule
$V{+}G$ (Native visual + CGF; P-AP $+2.29$~pp over $V$) & 90.03 & 87.30 & 57.88 & 74.98 & 64.96 & 52.74 & 73.76 \\
\rowcolor{mutedgray}\textbf{$G{+}U$ (Pure Gen + Und; zero $V$, zero ext.)} & \textbf{96.61} & 86.79 & 70.48 & 78.41 & \textbf{73.43} & \textbf{61.08} & \textbf{79.48} \\
$V{+}U$ (Native visual + Und) & 95.85 & 88.49 & 69.87 & 78.35 & 73.11 & 57.95 & 78.85 \\
$V{+}G{+}U$ (Full native MoT) & 96.08 & \textbf{88.73} & 69.75 & \textbf{79.13} & 73.37 & 58.37 & 79.14 \\
\midrule
\emph{Ref.\ External:} \texttt{DINOv2-L} patch-NN & 97.41 & 95.23 & 64.19 & 86.55 & 73.79 & 54.77 & 80.30 \\
\emph{Ref.\ External:} \texttt{DINOv2-L} $+U$ (fast, no CGF) & 97.79 & 92.61 & 70.59 & 86.85 & \textbf{77.41} & 60.31 & 82.03 \\
\emph{Ref.\ External:} \texttt{DINOv2-L} $+G$ (additive) & 97.76 & \textbf{95.26} & 63.84 & \textbf{87.62} & 74.05 & 57.63 & 81.18 \\
\emph{Ref.\ External:} \texttt{DINOv2-L} $+G{+}U$ (gated) & \textbf{97.81} & 92.11 & \textbf{70.71} & 86.46 & 77.27 & \textbf{61.92} & \textbf{82.28} \\
\bottomrule
\end{tabular}
\end{table}

\begin{table}[htbp]
\centering
\caption{\textbf{Target-free defect synthesis on VisA All-12 ($480$ test images aligned ID-for-ID with \texttt{Anomagic}\textsuperscript{$\dagger$}; uniform $5$-seed \texttt{ResNet18-UNet} trained on $32$ synthetic defects + real normals/class, mean$\pm$std).} Bold marks best \emph{target-free} method per mode. Under matched post-hoc feathering, \uniflow{} leads \emph{all} methods (incl.\ in-domain \texttt{Anomagic}\textsuperscript{$\dagger$}) on P-AP ($14.38\%$, $+6.59$~pp vs.\ \texttt{FLUX.2} $p{=}0.009$) and I-AUROC ($75.08\%$, vs.\ \texttt{OmniGen2} $74.44\%$), while in-ODE projection leads target-free P-AUROC ($66.06\%$), PRO@30 ($46.51\%$), and exterior PSNR ($46.88$~dB).}
\label{tab:app_p2}
\vspace{0.25em}
\scriptsize
\renewcommand{\arraystretch}{1.08}
\setlength{\tabcolsep}{4.8pt}
\begin{tabular}{@{}llcccccccc@{}}
\toprule
\textbf{Mode} & \textbf{Method} & \textbf{TF} & \textbf{PSNR (dB)$\uparrow$} & \textbf{Jump$\uparrow$} & \textbf{FD$\downarrow$} & \textbf{P-AUC (\%)} & \textbf{P-AP (\%)} & \textbf{PRO@30 (\%)} & \textbf{I-AUC (\%)} \\
\midrule
\multirow{5}{*}{\shortstack[l]{VisA All-12 \\ (\textit{Unclamped})}}
 & \texttt{BAGEL-7B-MoT} & \checkmark & $13.47$ & $0.135$ & $0.638$ & $62.05{\pm}4.86$ & $1.29{\pm}0.58$ & $32.63{\pm}4.73$ & $48.26{\pm}4.77$ \\
 & \texttt{OmniGen2} & \checkmark & $12.74$ & $0.089$ & $0.632$ & $\mathbf{69.85{\pm}5.10}$ & $2.08{\pm}1.36$ & $\mathbf{37.68{\pm}3.46}$ & $53.52{\pm}3.23$ \\
 & \texttt{FLUX.2-klein-4B} & \checkmark & $\mathbf{20.69}$ & $0.131$ & $\mathbf{0.526}$ & $59.96{\pm}4.17$ & $1.73{\pm}0.74$ & $30.01{\pm}4.95$ & $51.34{\pm}3.30$ \\
 & \texttt{Anomagic}\textsuperscript{$\dagger$} (\emph{in-domain}) & $\times$ & $32.73$ & $0.092$ & $0.450$ & $71.31{\pm}4.48$ & $9.98{\pm}0.86$ & $47.66{\pm}4.94$ & $68.88{\pm}5.48$ \\
 & \cellcolor{mutedgray}\textbf{\uniflow{} (unclamped)} & \cellcolor{mutedgray}\checkmark & \cellcolor{mutedgray}$15.86$ & \cellcolor{mutedgray}$\mathbf{0.259}$ & \cellcolor{mutedgray}$0.580$ & \cellcolor{mutedgray}$50.57{\pm}4.63$ & \cellcolor{mutedgray}$\mathbf{2.93{\pm}0.95}$ & \cellcolor{mutedgray}$26.58{\pm}3.80$ & \cellcolor{mutedgray}$\mathbf{64.83{\pm}4.39}$ \\
\midrule
\multirow{6}{*}{\shortstack[l]{VisA All-12 \\ (\textit{Feathered})}}
 & \texttt{BAGEL-7B-MoT} & \checkmark & $39.40$ & $0.204$ & $0.461$ & $62.06{\pm}2.42$ & $11.50{\pm}0.78$ & $39.10{\pm}3.70$ & $73.10{\pm}2.02$ \\
 & \texttt{OmniGen2} & \checkmark & $40.91$ & $0.189$ & $\mathbf{0.441}$ & $59.38{\pm}5.30$ & $9.22{\pm}1.65$ & $35.76{\pm}3.74$ & $74.44{\pm}4.14$ \\
 & \texttt{FLUX.2-klein-4B} & \checkmark & $44.46$ & $0.154$ & $0.452$ & $60.81{\pm}5.73$ & $7.78{\pm}1.53$ & $40.53{\pm}6.92$ & $69.69{\pm}3.89$ \\
 & \texttt{Anomagic}\textsuperscript{$\dagger$} (\emph{in-domain}) & $\times$ & $51.01$ & $0.082$ & $0.436$ & $78.34{\pm}4.23$ & $10.86{\pm}1.92$ & $56.24{\pm}5.88$ & $70.20{\pm}3.46$ \\
 & \cellcolor{mutedgray}\textbf{\uniflow{} (post-hoc)} & \cellcolor{mutedgray}\checkmark & \cellcolor{mutedgray}$39.69$ & \cellcolor{mutedgray}$\mathbf{0.264}$ & \cellcolor{mutedgray}$0.450$ & \cellcolor{mutedgray}$61.34{\pm}4.29$ & \cellcolor{mutedgray}$\mathbf{14.38{\pm}1.35}$ & \cellcolor{mutedgray}$43.16{\pm}5.99$ & \cellcolor{mutedgray}$\mathbf{75.08{\pm}4.87}$ \\
 & \cellcolor{mutedgray}\textbf{\uniflow{} (in-ODE)} & \cellcolor{mutedgray}\checkmark & \cellcolor{mutedgray}$\mathbf{46.88}$ & \cellcolor{mutedgray}$0.099$ & \cellcolor{mutedgray}$0.458$ & \cellcolor{mutedgray}$\mathbf{66.06{\pm}6.31}$ & \cellcolor{mutedgray}$11.14{\pm}1.27$ & \cellcolor{mutedgray}$\mathbf{46.51{\pm}8.16}$ & \cellcolor{mutedgray}$64.21{\pm}3.76$ \\
\bottomrule
\end{tabular}
\end{table}

\begin{table}[htbp]
\centering
\caption{\textbf{Negative-control audit of 1-step signed directional intervention ($+D$) and blind full-image cycle recovery across $5{,}455$ evaluated held-out images (1-shot, seed~0; pre-clipping direction norm matched to rel.\ err.\ $\le 1.6\times 10^{-7}$; whole-image perturbation scored inside defect mask).} Paired Wilcoxon signed-rank tests ($+D$ vs.\ $-D$) cover $1{,}258$/$1{,}200$/$993$ defective images; 2-step contraction ratios are suite means over $45$/$36$/$15$ samples (with $16$/$6$/$3$ cases $\ge 1$). VisA $+D$ vs.\ equal-norm random 95\% CI is $[-0.0072, -0.0031]$. A separate $2\times 2$ instruction$\times$reference check ($n{=}60/48/20$) confirms repair-with-reference yields the largest 1-step endpoint L1 and identity-without-reference the smallest, while 1-step DINO drops are negative across all arms. Strongly negative blind cycle recovery ($-377\%$ to $-583\%$) motivates testing localized editing.}
\label{tab:app_control1}
\vspace{0.25em}
\scriptsize
\renewcommand{\arraystretch}{1.12}
\setlength{\tabcolsep}{5.6pt}
\begin{tabular}{@{}lccccccc@{}}
\toprule
\textbf{Dataset} & \textbf{Def.\ $n$} & \textbf{$+D$ vs.\ $-D$ Win} & \textbf{Wilcoxon $p$} & \textbf{$+D$ Energy Drop} & \textbf{$+D$ vs.\ Rand} & \textbf{2-Step Contraction ($n$)} & \textbf{Blind Cycle Rec.} \\
\midrule
\textbf{MVTec-AD} & $1{,}258$ & $66.14\%$ & $1.56\times 10^{-36}$ & $-0.000413$ & $+0.002402$ & $0.8608$ ($45$; $16\ge 1$) & $-582.64\%$ \\
\textbf{VisA} & $1{,}200$ & $58.92\%$ & $2.12\times 10^{-14}$ & $-0.005326$ & $-0.005129$ & $0.6845$ ($36$; $6\ge 1$) & $-376.94\%$ \\
\textbf{MVTec-LOCO} & $993$ & $51.16\%$ & $0.1612$ (n.s.) & $-0.008673$ & $+0.000254$ & $0.7170$ ($15$; $3\ge 1$) & $-378.82\%$ \\
\bottomrule
\end{tabular}
\end{table}

\begin{table}[htbp]
\centering
\caption{\textbf{Controlled causal probe of GT-free autonomous diagnose-then-repair on $120$ real multi-defect images ($60$ MVTec-AD, $60$ VisA; frozen \texttt{DINOv2-L} scorer; strictly using the first predicted box with zero GT input).} Companion to \cref{fig:forest}. Zero-box images contribute $0\%$ suppression and $100\%$ retention to full-cohort means; exterior PSNR covers valid-box subsets only. Paired $\Delta$ reports \textbf{\uniflow{} minus arm} (pp) with 4,000-resample paired mean bootstrap 95\% CI and two-sided Wilcoxon signed-rank $p$.}
\label{tab:app_control2}
\vspace{0.25em}
\scriptsize
\renewcommand{\arraystretch}{1.08}
\setlength{\tabcolsep}{1.1pt}
\begin{tabular}{@{}lcccccc@{}}
\toprule
\textbf{Arm} & \textbf{Box} & \textbf{IoU$>0$/$.5$/mIoU} & \textbf{Target \% (Med)} & \textbf{Retention \% (Med)} & \textbf{PSNR (dB)} & \textbf{UniFlow $-$ Arm (pp; 95\% CI, $p$)} \\
\midrule
\multicolumn{7}{@{}l}{\textbf{Panel A: MVTec-AD ($N=60$ Real Multi-Defect Images)}} \\
\rowcolor{mutedgray}\textbf{\uniflow{} (own box)} & $57/60$ & $91.7$/$38.3$/$0.429$ & $+15.05$ ($+14.92$) & $93.02$ ($99.07$) & $47.94$ & \emph{Reference arm} \\
Shifted mask & $57/60$ & $57/57$ core px & $+0.38$ ($+0.19$) & $99.92$ ($100.02$) & $48.67$ & \gain{$+14.67$} $[+10.26,+19.04]$, $p{=}5.5\text{e-}7$ \\
\texttt{Telea} (same box) & $57/60$ & Same box $B$ & $-10.76$ ($-8.16$) & $108.20$ ($101.17$) & $83.53$ & \gain{$+25.81$} $[+20.84,+30.69]$, $p{=}8.0\text{e-}10$ \\
Ring Blur (same box) & $57/60$ & Same box $B$ & $-9.95$ ($-5.15$) & $106.15$ ($100.46$) & $59.56$ & \gain{$+25.00$} $[+20.50,+29.63]$, $p{=}2.6\text{e-}10$ \\
\texttt{Ref-Paste} (same box) & $57/60$ & Same box $B$ & $+30.97$ ($+33.63$) & \cost{$86.02$} ($98.92$) & $55.07$ & $-15.92$ tgt; Non-Tgt Ret. \gain{$+7.00$} ($p{=}5.7\text{e-}5$) \\
Stage~1 (same box) & $57/60$ & Same box $B$ & $+15.22$ ($+15.44$) & $93.46$ ($98.98$) & $47.93$ & $-0.18$ $[-0.90,+0.50]$, $p{=}0.833$ \\
Base (same box) & $57/60$ & Same box $B$ & $+16.36$ ($+13.39$) & $93.74$ ($99.20$) & $47.91$ & $-1.31$ $[-5.73,+3.04]$, $p{=}0.570$ \\
Stage~1 (own box) & $60/60$ & $91.7$/$43.3$/$0.464$ & $+13.83$ ($+16.72$) & $94.56$ ($99.32$) & $44.36$ & $+1.22$ $[-0.68,+3.21]$, $p{=}0.222$; \gain{$+3.58$}~dB \\
Base (own box) & $46/60$ & $71.7$/$23.3$/$0.278$ & $+12.93$ ($+8.64$) & $94.72$ ($99.84$) & $39.73$ & $+2.12$ ($p{=}0.528$); \gain{$+20.0$} hit, $+8.21$~dB \\
\midrule
\multicolumn{7}{@{}l}{\textbf{Panel B: VisA ($N=60$ Real Multi-Defect Images)}} \\
\rowcolor{mutedgray}\textbf{\uniflow{} (own box)} & $52/60$ & $78.3$/$26.7$/$0.320$ & $+8.08$ ($+1.67$) & $101.47$ ($100.00$) & $43.34$ & \emph{Reference arm} \\
Shifted mask & $52/60$ & $52/52$ core px & $+0.26$ ($+0.03$) & $99.92$ ($100.00$) & $43.68$ & \gain{$+7.82$} $[+3.36,+12.31]$, $p{=}2.1\text{e-}3$ \\
\texttt{Telea} (same box) & $52/60$ & Same box $B$ & $-14.42$ ($-10.73$) & $109.34$ ($100.97$) & $82.98$ & \gain{$+22.49$} $[+17.53,+27.30]$, $p{=}2.3\text{e-}9$ \\
Ring Blur (same box) & $52/60$ & Same box $B$ & $-11.63$ ($-7.61$) & $108.03$ ($101.04$) & $61.17$ & \gain{$+19.71$} $[+13.46,+26.21]$, $p{=}7.0\text{e-}8$ \\
\texttt{Ref-Paste} (same box) & $52/60$ & Same box $B$ & $+14.86$ ($+13.60$) & $94.48$ ($99.95$) & $54.79$ & $-6.78$ tgt; Non-Tgt Ret. $+7.00$ ($p{=}0.109$) \\
Stage~1 (same box) & $52/60$ & Same box $B$ & $+7.75$ ($+1.51$) & $101.42$ ($100.00$) & $43.33$ & $+0.33$ $[-0.70,+1.70]$, $p{=}0.855$ \\
Base (same box) & $52/60$ & Same box $B$ & $+8.30$ ($+2.36$) & $99.75$ ($100.14$) & $43.37$ & $-0.22$ $[-4.95,+4.41]$, $p{=}0.935$ \\
Stage~1 (own box) & $57/60$ & $80.0$/$26.7$/$0.333$ & $+9.17$ ($+6.55$) & $99.54$ ($100.00$) & $40.82$ & $-1.09$ $[-3.91,+1.60]$, $p{=}0.241$; \gain{$+2.52$}~dB \\
Base (own box) & $31/60$ & $46.7$/$10.0$/$0.151$ & $+10.38$ ($+0.00$) & $96.33$ ($100.00$) & $37.62$ & $-2.30$ ($p{=}0.311$); \gain{$+31.6$} hit, $+5.72$~dB \\
\midrule
\multicolumn{7}{@{}l}{\textbf{Panel C: Combined Cohort ($N=120$ Real Multi-Defect Images)}} \\
\rowcolor{mutedgray}\textbf{\uniflow{} (own box)} & $109/120$ & $85.0$/$32.5$/$0.375$ & $+11.56$ ($+11.12$) & $97.25$ ($99.91$) & $45.74$ & \emph{Reference arm} \\
Shifted mask & $109/120$ & $109/109$ core px & $+0.32$ ($+0.09$) & $99.92$ ($100.00$) & $46.29$ & \gain{$+11.24$} $[+8.10,+14.40]$, $p{=}5.6\text{e-}9$ \\
\texttt{Telea} / \texttt{Blur} (same box) & $109/120$ & Same box $B$ & $-12.59$ / $-10.79$ & $108.77$ / $107.09$ & $83.3$/$60.3$ & \gain{$+24.15$} ($1.2\text{e-}17$) / \gain{$+22.35$} ($9.6\text{e-}17$) \\
\texttt{Ref-Paste} (same box) & $109/120$ & Same box $B$ & $+22.91$ ($+24.00$) & \cost{$90.25$} ($99.53$) & $54.94$ & $-11.35$ tgt; Non-Tgt Ret. \gain{$+7.00$} ($p{=}3.9\text{e-}5$) \\
Stage~1 (same / own box) & $109$ / $117$ & $85.8$/$35.0$/$0.399$ & $+11.49$ / $+11.50$ & $97.44$ / $97.05$ & $45.7$/$42.6$ & $+0.08$ ($p{=}0.79$) / $+0.06$ ($p{=}0.96$); \gain{$+3.11$}~dB \\
Base (own box) & $77/120$ & $59.2$/$16.7$/$0.214$ & $+11.65$ ($+0.39$) & $95.53$ ($100.00$) & $38.88$ & $-0.09$ ($p{=}0.838$); \gain{$+25.8$} hit, $+6.86$~dB \\
\bottomrule
\end{tabular}
\end{table}

\clearpage
\begin{table}[htbp]
\centering
\caption{\textbf{Extended mechanistic controls under one unified model: bidirectional error-rescue matrix (Panel~A), zero-shot \motgen{}$\to$\und{} Self-CGF feedback boundary (Panel~B), 27-class CGF ablation (Panel~C), and 8-category asymmetric vs.\ symmetric raw CGF control (Panel~D).} All rows use the same model without weight switching or retraining.}
\label{tab:app_rebuttal}
\vspace{0.3em}
\scriptsize

\textbf{Panel A: Bidirectional Error-Rescue Matrix ($V{+}G$ vs.\ $U \to$ Joint $V{+}G{+}U$; Seed~0, $9{,}017$ Split Evals / $8{,}442$ Unique Images; $575$ \texttt{LOCO} Normals Shared)}
\vspace{0.2em}

\renewcommand{\arraystretch}{1.08}
\setlength{\tabcolsep}{5.2pt}
\begin{tabular}{@{}lcccc@{}}
\toprule
\textbf{Suite / Anomaly Split ($n$)} & \textbf{$U$ Rescues ($V{+}G$ Wrong)} & \textbf{$V{+}G$ Rescues ($U$ Wrong)} & \textbf{Joint Breaks Both-Right} & \textbf{Net Rescued Errors} \\
\midrule
\texttt{MVTec-AD} ($1{,}725$) & $150 / 170$ ($88.2\%$) & $27 / 52$ ($51.9\%$) & $1$ & \gain{$+176$} \\
\texttt{VisA} ($2{,}162$) & $209 / 251$ ($83.3\%$) & $107 / 267$ ($40.1\%$) & $6$ & \gain{$+310$} \\
\texttt{MVTec-LOCO} Logical ($1{,}136$) & $172 / 223$ ($77.1\%$) & $61 / 173$ ($35.3\%$) & $3$ & \gain{$+230$} \\
\texttt{MVTec-LOCO} Structural ($1{,}007$) & $102 / 147$ ($69.4\%$) & $63 / 137$ ($46.0\%$) & $1$ & \gain{$+164$} \\
\texttt{GoodsAD} ($2{,}987$) & $392 / 871$ ($45.0\%$) & $458 / 751$ ($61.0\%$) & $\mathbf{0}$ & \gain{$+850$} \\
\rowcolor{mutedgray}\textbf{Total ($9{,}017$ split evals)} & $\mathbf{1{,}025}$ & $\mathbf{716}$ & $\mathbf{11}$ ($0.12\%$) & \gain{$\mathbf{+1{,}730}$} \\
\bottomrule
\end{tabular}

\vspace{0.75em}
\textbf{Panel B: Zero-Shot \motgen{}$\to$\und{} Self-CGF Feedback Boundary ($400$ \texttt{MMAD-BBox} Images, Same Model)}
\vspace{0.2em}

\renewcommand{\arraystretch}{1.08}
\setlength{\tabcolsep}{5.0pt}
\begin{tabular}{@{}lccccc@{}}
\toprule
\textbf{Inference Feedback Condition} & \textbf{Parse Rate} & \textbf{Strict mIoU} & \textbf{Union mIoU} & \textbf{ACC@0.5} & \textbf{ACC@0.3} \\
\midrule
\rowcolor{mutedgray}\textbf{Direct \und{} (no CGF feedback; default)} & $\mathbf{100.0\%}$ & $\mathbf{28.95\%}$ & $\mathbf{34.66\%}$ & $\mathbf{32.75\%}$ & $\mathbf{50.25\%}$ \\
CGF-box-only (thresholded flow map, no \und{}) & $15.0\%$ & --- & $4.51\%$ & $3.50\%$ & --- \\
Self-CGF Heatmap Overlay (\emph{Aligned} symmetric CGF) & $100.0\%$ & $26.81\%$ & $32.29\%$ & $31.00\%$ & $46.50\%$ \\
Self-CGF Heatmap Overlay (\emph{Shifted} control) & $100.0\%$ & $26.17\%$ & $32.02\%$ & $31.00\%$ & $47.00\%$ \\
Self-CGF Full Evidence (Heatmap + Text Hint, \emph{Aligned}) & $100.0\%$ & $23.99\%$ & $29.46\%$ & $27.00\%$ & $44.00\%$ \\
Self-CGF Full Evidence (Heatmap + Text Hint, \emph{Shifted}) & $100.0\%$ & $21.20\%$ & $26.75\%$ & $25.00\%$ & $39.50\%$ \\
\bottomrule
\end{tabular}

\vspace{0.75em}
\textbf{Panel C: Symmetric Matched-Reference CGF Causal Ablation (MVTec-AD + VisA, $27$ classes $\times$ $3$ 4-shot seeds, mean$\pm$std)}
\vspace{0.2em}

\renewcommand{\arraystretch}{1.10}
\setlength{\tabcolsep}{5.2pt}
\begin{tabular}{@{}lcccc@{}}
\toprule
\textbf{Readout Variant (All Symmetric Matched-Ref CGF)} & \textbf{I-AUROC (\%)} & \textbf{P-AUROC (\%)} & \textbf{PRO@30 (\%)} & \textbf{P-AP (\%) / $\Delta$ vs.\ \texttt{DINOv2-L}} \\
\midrule
Frozen \texttt{DINOv2-L} patch-NN (4-shot) & $96.44{\pm}0.22$ & $97.21{\pm}0.06$ & $93.77{\pm}0.18$ & $54.00{\pm}0.28$ (ref.) \\
Pure raw symmetric CGF ($G_{\text{raw}}$, uncalibrated) & $83.55{\pm}0.61$ & $88.91{\pm}0.21$ & $75.70{\pm}0.15$ & $32.31{\pm}0.24$ (pure CGF) \\
Pure calibrated symmetric CGF ($G_{\text{cal}}$) & $83.63{\pm}0.61$ & $89.13{\pm}0.22$ & $76.04{\pm}0.15$ & $32.59{\pm}0.25$ ($+0.28$ cal.) \\
\rowcolor{mutedgray}\textbf{Fused \texttt{+DINOv2-L} (additive, \cref{tab:detection})} & $\mathbf{96.65{\pm}0.21}$ & $\mathbf{97.32{\pm}0.06}$ & $\mathbf{94.06{\pm}0.14}$ & $\mathbf{56.00{\pm}0.27}$ (\gain{$+2.00$}, $p{=}5.5\text{e-}5$) \\
Fused \texttt{+DINOv2-L} (gated) & $96.63{\pm}0.20$ & $97.31{\pm}0.06$ & $94.03{\pm}0.15$ & $55.58{\pm}0.29$ (\gain{$+1.58$}, $p{=}5.9\text{e-}3$) \\
\bottomrule
\end{tabular}

\vspace{0.75em}
\textbf{Panel D: Asymmetric vs.\ Symmetric Matched-Reference Raw CGF Control ($192$ Images Across $8$ Held-Out Categories, 0 Calibration)}
\vspace{0.2em}

\setlength{\tabcolsep}{4.8pt}
\begin{tabular*}{\linewidth}{@{\extracolsep{\fill}}llrrrr@{}}
\toprule
\textbf{Subset (Categories)} & \textbf{Reference Protocol} & \textbf{I-AUROC (\%)} & \textbf{P-AUROC (\%)} & \textbf{P-AP (\%)} & \textbf{P-F1max (\%)} \\
\midrule
All $8$ categories ($192$ img) & Asymmetric (repair sees $R$ only) & $\mathbf{83.50}$ & $\mathbf{84.51}$ & $31.04$ & $34.18$ \\
All $8$ categories ($192$ img) & \textbf{Symmetric (both branches see $R$)} & $78.12$ & $84.14$ & $\mathbf{38.30}$ (\gain{$+7.26$}) & $\mathbf{40.45}$ (\gain{$+6.27$}) \\
\midrule
MVTec-AD ($3$ cats: bottle, cable, wood) & Asymmetric / \textbf{Symmetric} & $86.72$ / $\mathbf{95.05}$ & $89.81$ / $\mathbf{93.06}$ & $49.46$ / $\mathbf{66.03}$ & $48.99$ / $\mathbf{63.90}$ \\
VisA ($3$ cats: candle, cashew, pcb1) & Asymmetric / \textbf{Symmetric} & $\mathbf{88.80}$ / $76.30$ & $\mathbf{88.49}$ / $87.34$ & $25.46$ / $\mathbf{28.60}$ & $31.43$ / $\mathbf{33.04}$ \\
MVTec-LOCO ($2$ cats: breakfast\_box, juice\_bottle) & Asymmetric / \textbf{Symmetric} & $\mathbf{70.70}$ / $55.47$ & $\mathbf{70.60}$ / $65.96$ & $\mathbf{11.77}$ / $11.24$ & $16.09$ / $\mathbf{16.38}$ \\
\bottomrule
\end{tabular*}
\end{table}

\clearpage
\section{Additional Qualitative Comparisons}
\label{sec:app_qual}

\begin{figure}[htbp]
\centering
\includegraphics[width=\textwidth,height=0.72\textheight,keepaspectratio]{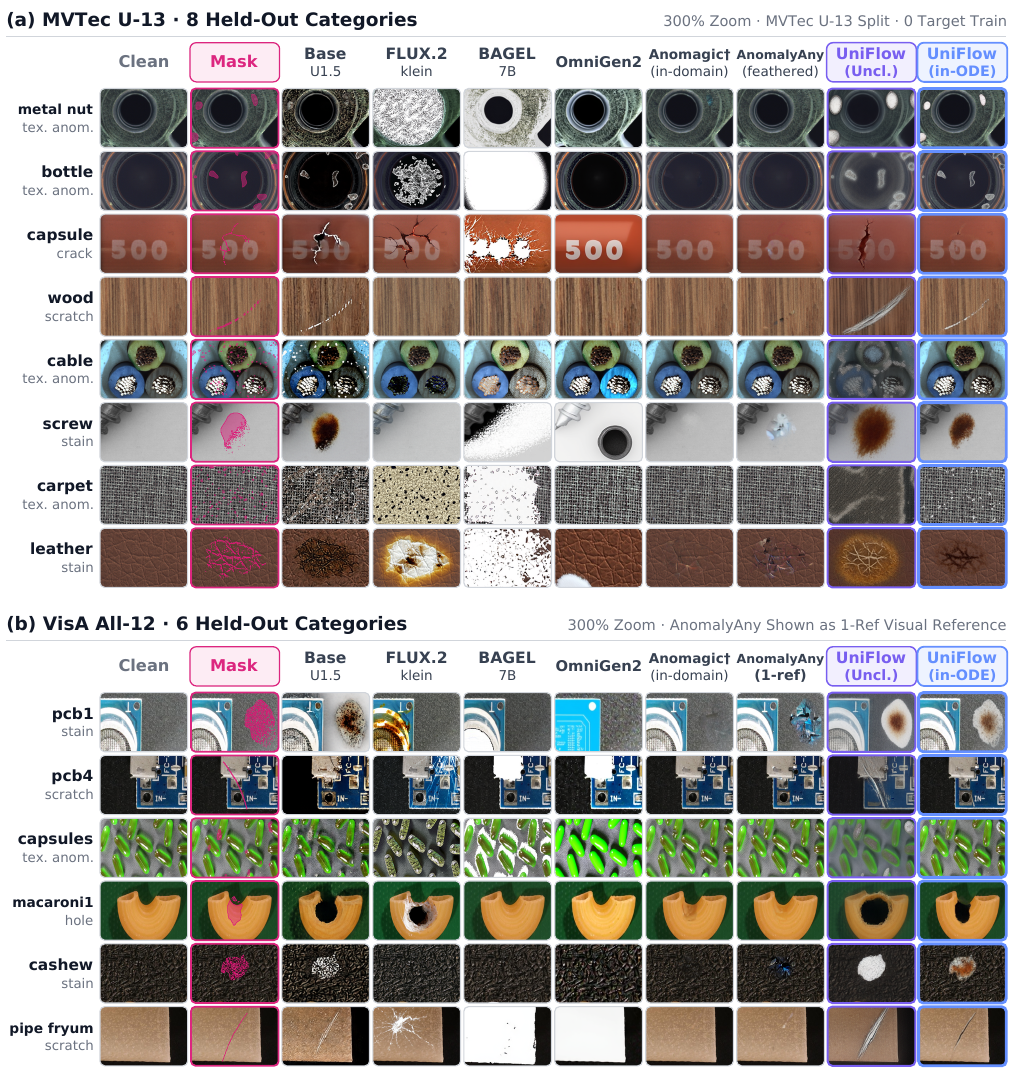}
\caption{\textbf{300\%-zoom qualitative synthesis comparison across 8 methods (including unclamped and feathered \uniflow{}) on 14 held-out examples (8 MVTec U-13, 6 VisA All-12; \texttt{AnomalyAny} on VisA shown strictly as a single-sample visual reference).} Provided as a qualitative showcase of defect realism and boundary integration.}
\label{fig:app_gallery}
\end{figure}

\clearpage

\begin{figure}[htbp]
\centering
\includegraphics[width=\textwidth,height=0.84\textheight,keepaspectratio]{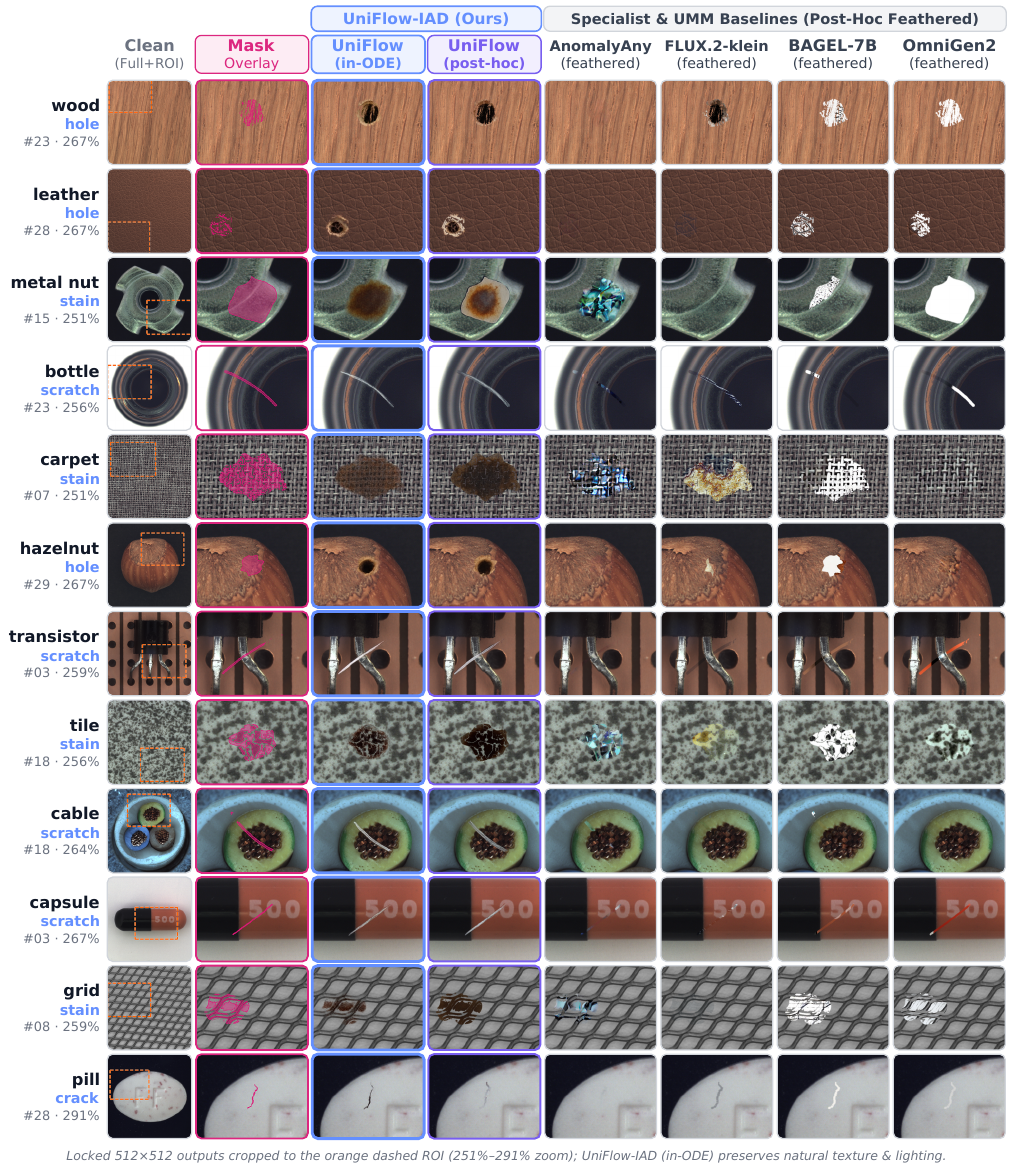}
\caption{\textbf{Curated target-free defect synthesis gallery across $12$ distinct industrial materials ($251\%$--$291\%$ ROI zoom, $512^2$ outputs, $0$ target-domain training).} Comparing \uniflow{} under both in-ODE projection and common post-hoc feathering against \texttt{AnomalyAny}, \texttt{FLUX.2-klein}, \texttt{BAGEL-7B}, and \texttt{OmniGen2} (all post-hoc feathered).}
\label{fig:app_extra_gen}
\end{figure}

\clearpage

\end{document}